\documentclass[letterpaper]{article} 
\usepackage{aaai2027}  
\usepackage[hyphens]{url}  
\usepackage{graphicx} 
\usepackage{natbib}  
\usepackage{caption} 
\usepackage{booktabs}

\usepackage{amsmath, amssymb}
\usepackage{amsthm}
\usepackage{subcaption}
\theoremstyle{definition}
\newtheorem{proposition}{Proposition}

\title{Perturbing the Path: Hard-Clock Flow Matching as a Limited-Data Regularizer}
\author{
    Hyun-Tae Choi\textsuperscript{\rm 1},
    Kensuke Nakamura\textsuperscript{\rm 1},
    Xiahai Zhuang\textsuperscript{\rm 2},
    Byung-Woo Hong\textsuperscript{\rm 1}\corresponding
}
\affiliations{
    \textsuperscript{\rm 1}Chung-Ang University\\
    \textsuperscript{\rm 2}Fudan University\\
    \{hyuntae, kensuke\}@image.cau.ac.kr,
    zxh@fudan.edu.cn, hong@cau.ac.kr
}

\begin{document}

\maketitle

\begin{abstract}
In flow matching (FM) with a shared linear interpolation schedule across spatial locations, the source latent, current state, and time uniquely determine the target velocity. When training data are scarce, this relationship may encourage the model to memorize individual training examples.
Common limited-data remedies modify the data pipeline, model architecture, or optimization, but do not directly address this path-induced shortcut.
We instead perturb the training path with an endpoint-preserving \emph{hard clock}: each spatial position starts transport at a random hidden time, leaving the target uncertain even when the source is recognized.
The method preserves the endpoints, per-location interpolation directions, squared-error loss form, architecture, and sampler.
For the hard-clock path, minimizing the expected squared-error FM loss yields a velocity field that satisfies the weak continuity equation for the prescribed intermediate distributions.
For the same pair of endpoints, different clock draws produce different training states and velocity targets.
We hypothesize that this variation helps limit overfitting to individual examples when data are scarce, but that its benefit may shrink or reverse as the dataset grows.
Across all six limited-data settings, hard-clock FM achieves lower FID and higher recall than base FM. These results show that our hard clock can improve sample quality and broaden coverage of the target distribution when training data are scarce.
\end{abstract}
%
%
\section{Introduction}\label{sec:intro}

Flow Matching (FM)~\cite{fm}, building on continuous normalizing flows~\cite{ode,normalize_flow}, learns to transport samples between a base distribution and the data distribution by regressing a velocity field.
A common choice is to linearly interpolate between paired data and noise samples during training. This construction gives a simple velocity target and can support generation with few ordinary differential equation (ODE) solver steps~\cite{rectified_flow}.
Probability paths and noise schedules also play a central role in diffusion and score-based models~\cite{ddpm,sde_generative_model,elucidating_ddpm}.
Latent-space training has scaled these models and FM to high-resolution images~\cite{ldm,latent_fm}, but the effect of the FM training path when data are scarce remains less understood.

Consider a data latent $x_0$ paired with Gaussian noise $x_1$. Under shared linear interpolation, a model that recognizes $x_0$ can recover the target velocity by dividing the displacement $x_t-x_0$ by the elapsed time $t>0$. With few training examples, this shortcut may encourage memorization.
Prior work on limited-data generation has explored data augmentation and discriminator design in GANs~\cite{styleganada,diffaug,projected_gan}, as well as shifted data augmentation in diffusion models~\cite{shifted_data_augmentation}.
We investigate whether changing the training path itself can regularize FM.

\begin{figure*}[t]
\centering
\includegraphics[width=0.78\textwidth]{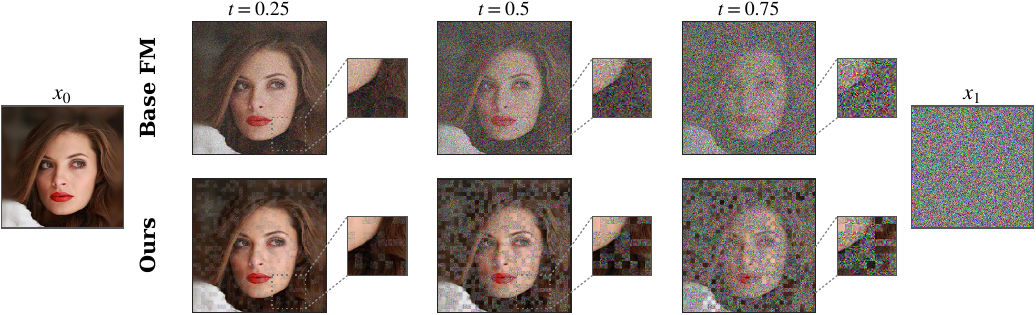}
\caption{\textbf{Hard-clock training path.} Base FM (top) moves all spatial locations synchronously from the data latent $x_0$ to the noise sample $x_1$. Hard-clock FM (bottom) holds each location at its initial data value until a hidden random unlock time, then moves it linearly to its paired noise value by $t=1$.}
\label{fig:teaser}
\end{figure*}

Our \emph{hard-clock} path assigns each latent spatial location a random unlock time (Figure~\ref{fig:teaser}). Each location keeps its value in $x_0$ until it unlocks, then moves at constant velocity to its paired noise value by $t=1$. The network sees only $x_t$ and $t$. Recognizing $x_0$ reveals how much a moving location's value has changed. To recover its velocity from that change, the network would also need to know when it started moving.

For fixed endpoints, a later start leaves less time to reach the same noise value and thus requires faster motion. Resampling the clock can therefore change both the state and target at the same $t$. Section~\ref{subsec:regularization} analyzes how these changes affect the loss. We hypothesize that hiding the start times discourages example-wise fitting when data are scarce. With more data, this benefit may diminish, and asynchronous motion may hinder learning spatial patterns shared across examples.

Across all six evaluated limited-data settings, hard-clock FM achieves lower Fr\'echet Inception Distance (FID)~\cite{fid_heusel} and higher recall~\cite{precision_recall} than base FM.
Sweeps over nested training subsets show that base FM regains the FID lead on FFHQ and LSUN-Church as the training set grows.

We contribute \emph{(i)} an endpoint-preserving, spatially asynchronous training path that retains the standard FM loss form, architecture, and sampler, \emph{(ii)} a characterization of the population velocity field and an analysis of how hidden unlock times affect the velocity target and the training loss, and \emph{(iii)} an empirical study of when hard-clock FM helps and when its advantage reverses, supported by data-quantity sweeps, regularization controls, training dynamics, and memorization diagnostics.
%
%
\section{Related Work}\label{sec:related}
\paragraph{Probability paths, schedules, and objectives.}
FM work studies the Stochastic Interpolants (SI) framework and interpolant design~\cite{stochastic_fm,stochasitc_interpolants,sit}, endpoint couplings~\cite{minibatch_fm,multisample_fm}, curvature and rectified-flow scaling~\cite{ode_trajectory,scaling_rf}, task-adapted paths~\cite{Elucidating_path_fm}, interpolation schedules~\cite{lipschitz_schedule}, and density-weighted regression objectives~\cite{geometric_regualrization_fm}, chiefly for geometry, efficiency, or robustness.
Latent-noise SI leaves the target underdetermined by moving intermediate states off the endpoint segment, although it was not introduced as a limited-data regularizer.
Our hard clock instead keeps each spatial location on the segment between its paired data and noise values, randomizes when its motion begins, and keeps that start time latent to the network.
Recent Carr\'e du champ flow matching (CDC-FM)~\cite{cdc_fm} estimates data-dependent anisotropic conditionals from local latent geometry and smooths empirical endpoints, while our data-independent clock preserves local endpoint displacements.
\paragraph{Asynchronous generative time.}
Component-wise asynchronous models assign different times or noise levels to tokens, windows, dimensions, pixels, or action components and typically expose those times for controllability or alignment~\cite{diffusion_forcing,rolling_diffusion,Combostoc,asyncvla}; AsynDM instead modifies pixel-wise schedules at inference using a pretrained diffusion model~\cite{asynchronous_ddpm}.
Blurring and inverse-heat processes induce scale-dependent evolution~\cite{heat_dissipation,blur_ddpm}, whereas Falck et al.~\cite{fourier_ddpm} analyze the frequency hierarchy of standard DDPM and study a frequency-uniform alternative.
We hide and marginalize the unlock field, using it only during training while leaving the model and sampler unchanged.
\paragraph{Limited-data generative modeling.}
Limited-data generation has been addressed through augmentation~\cite{styleganada,diffaug}, loss regularization~\cite{regualrization_ad_net}, self-supervised or projected discriminator designs~\cite{few_shot_gan,projected_gan}, pretrained transfer~\cite{limted_data_gan}, regularization by nontransferable pre-trained models~\cite{nontransferable_limited_data}, and constrained diffusion denoisers with compressed representations and mixed augmentation~\cite{ld_diffusion}.
WILD-Diffusion~\cite{wild_diffusion} expands training support with synthetic samples inside a Wasserstein uncertainty set, while shifted data augmentation (SDA)~\cite{shifted_data_augmentation} uses a noise-shifted auxiliary diffusion path to suppress augmentation leakage.
We regularize each fixed endpoint pair solely through its temporal progress.
Section~\ref{subsec:related_methods} retrains SI and CDC-FM under our FM protocol and evaluates SDA within a matched DDPM pipeline.
\paragraph{Memorization and data copying.}
Memorization and data copying have been formalized across deep generative models~\cite{ev_gm,data_copy_gm,memorization_pm}, and diffusion models can replicate training examples, motivating diffusion-specific detection, measurement, and mitigation~\cite{data_copy_ddpm,training_data_copy_ddpm,memorization_ddpm,memorization_free_ddpm,memorization_measure_ddpm,fg_bg_memorization_ddpm}.
Our mechanism targets example-wise velocity fitting rather than copying itself, so we evaluate near-replication as a separate empirical diagnostic.
%
%
%
\section{Preliminaries}\label{sec:Preliminaries}
Let $p_0$ be the empirical distribution of data latents from a pretrained autoencoder~\cite{ldm,latent_fm}, $p_1$ a standard Gaussian, and $t=0$ and $t=1$ denote data and base.
For independent $x_0\sim p_0$ and $x_1\sim p_1$, we call $x_0$ the \emph{data source} and $x_1$ the \emph{noise endpoint}.
FM constructs the straight training path and its velocity target as
\begin{align}
    & x_t = (1-t)\,x_0 + t\,x_1, \qquad t\in[0,1], \label{eq:fm_state_in_trajectory}\\
    & \frac{dx_t}{dt} = u_t=x_1-x_0. \label{eq:fm_velocity}
\end{align}
When $t\sim\mathrm{Uniform}(0,1)$, a neural velocity field $v_\theta$, parameterized by $\theta$, regresses the straight-path target with
\begin{equation}\label{eq:fm_objective}
    \mathcal{L}_{\mathrm{FM}}(\theta)
    =
    \mathbb{E}_{x_0,x_1,t}
    \big[\|v_\theta(x_t,t)-u_t\|_2^2\big].
\end{equation}
At inference, sampling integrates the following ODE from $t=1$ to $0$:
\begin{equation}\label{eq:ode_trajectory}
    \frac{dx_t}{dt}=v_\theta(x_t,t).
\end{equation}
%
%
%
\section{Method}\label{sec:method}
%
\subsection{Endpoint-Preserving Hard-Clock Path}\label{subsec:hardclock}
For the independent endpoints $x_0,x_1\in\mathbb{R}^{C\times H\times W}$ of Section~\ref{sec:Preliminaries}, we replace scalar progress in Eq.~\eqref{eq:fm_state_in_trajectory} with a spatial field $\alpha_t\in[0,1]^{H\times W}$ and write the resulting state as
\begin{equation}\label{eq:perturbed_path}
    x_t = \big(1-\alpha_t\big)\odot x_0 + \alpha_t \odot x_1,
\end{equation}
where $\odot$ denotes elementwise multiplication, and every $H\times W$ field is broadcast across channels.
At each spatial location, $\alpha_t$ is a scalar shared across channels, so that location remains on the segment between its paired values in $x_0$ and $x_1$.
If all locations shared one progress coefficient, Eq.~\eqref{eq:perturbed_path} would reduce to a scalar interpolation on the global straight path; because the coefficients differ by location, the complete state generally does not lie on that path.
\par
For each training tuple, we draw the entries of $M\in[0,1]^{H\times W}$ independently from $\mathrm{Uniform}[0,1]$ and \mbox{define the unlock-time field}
\begin{equation}\label{eq:unlock_field}
    S=\tau_{\max}M^{\odot\kappa}\in[0,\tau_{\max}]^{H\times W}.
\end{equation}
Here $\tau_{\max}\in(0,1)$ sets the latest unlock time and the elementwise exponent $\kappa>0$ shapes its distribution.
Appendix~B compares alternative unlock fields.
The gate~and~progress~fields are
\begin{equation}\label{eq:progress}
    \begin{aligned}
        B_t
        &= \mathbf{1}[t\ge S]
        \in\{0,1\}^{H\times W},\\
        \alpha_t
        &= B_t\odot\frac{t-S}{1-S},
    \end{aligned}
\end{equation}
where $\alpha_t\in[0,1]^{H\times W}$ is the resulting pixel-wise progress field.
At a location with unlock time $s$, progress stays at zero until $t=s$ and then increases linearly as $(t-s)/(1-s)$.
Regardless of the sampled unlock times, every location is at its data value at $t=0$ ($\alpha_0=0$) and reaches its paired noise value at $t=1$ ($\alpha_1=1$).
The total change in progress at each location is therefore $\int_0^1 \partial_t\alpha_t\,dt=\alpha_1-\alpha_0=1$.
If all locations unlock at $t=0$ ($S\equiv0$), then $\alpha_t=t$ everywhere, recovering the linear interpolation used in base FM.
\par
We set both clock parameters before training. We use $\kappa>1$ so that most locations begin moving early while some remain at their data values until later. To choose a specific $\kappa$, we measure how much the start times vary across locations. For fixed $\tau_{\max}$, the variance of the unlock times is $\tau_{\max}^2\left[\frac{1}{2\kappa+1}-\frac{1}{(\kappa+1)^2}\right]$. This variance is largest at $\kappa=(1+\sqrt{5})/2$. We use $\kappa=2$, which retains $98.6\%$ of~the~maximum variance.

We want locations to progress more slowly on average than in base FM early in the path and faster later. We use the midpoint $t=0.5$ as the intended transition. At that time, a location that is still locked makes no progress, while one that has unlocked moves faster than in base FM. We choose $\tau_{\max}$ so that the average speed across locations in hard-clock FM matches that of base FM at $t=0.5$. With $\kappa=2$, this gives $\tau_{\max}\simeq0.777$. We round to $\tau_{\max}=0.8$, shifting the transition slightly later, to $t\simeq0.51$.

On CelebA-HQ 5k, $\kappa=1$ and $\kappa=2$ give nearly identical FID at $\tau_{\max}=0.8$, while $\kappa=2$ gives higher recall. Increasing $\tau_{\max}$ to $0.9$ improves both metrics on this subset (Appendix~A.7, Table~S3).
%
\subsection{Path-Induced Velocity and  Objective}\label{subsec:objective}
Away from the unlock instants, the pixel-wise rate is $\rho_t:=\partial_t\alpha_t=B_t/(1-S)$, so differentiating Eq.~\eqref{eq:perturbed_path} gives
\begin{equation}\label{eq:perturbed_velocity}
    u_t
    = \frac{\partial x_t}{\partial t}
    = \rho_t \odot (x_1 - x_0).
\end{equation}
The supervised velocity is the time derivative of the path that produced the training state. The usual target $x_1-x_0$ is the derivative of Eq.~\eqref{eq:fm_state_in_trajectory}. At location $i$, Eq.~\eqref{eq:perturbed_velocity} gives zero before unlocking and $(x_{1,i}-x_{0,i})/(1-S_i)$ afterward. Setting $S\equiv0$ recovers the straight-path target. The path is continuous at each unlock instant. We take the post-unlock velocity there, which leaves the expected loss unchanged because $t$ is sampled independently and continuously. Since $\rho_t\le(1-\tau_{\max})^{-1}$, finite endpoint second moments give $\mathbb{E}\|u_t\|_2^2\le (1-\tau_{\max})^{-2}\mathbb{E}\|x_1-x_0\|_2^2<\infty$.
\par
The standard FM loss on hard-clock state--target pairs is
\begin{equation}\label{eq:pert_objective}
    \mathcal{L}(\theta)
    =
    \mathbb{E}_{x_0,\,x_1,\,t,\,M}
    \left[
    \left\|
    v_\theta\!\left(x_t,t\right) - u_t
    \right\|_2^2
    \right].
\end{equation}
During training, we use the sampled unlock field $S$ and time $t$ to compute the progress $\alpha_t$ and rate $\rho_t$, which determine the state $x_t$ and target velocity $u_t$ for a given endpoint pair. The network receives only $(x_t,t)$, and the loss retains the squared-error form of Eq.~\eqref{eq:fm_objective}.

At a fixed time $t$, different endpoint pairs and unlock fields can produce the same state $x_t$ with different target velocities, yet the network receives the same input $(x_t,t)$ and must predict a single velocity.
Proposition~\ref{prop:marginal} shows what this velocity is and why it remains a valid FM velocity field.

\begin{proposition}[Marginal consistency]\label{prop:marginal}
Assume that $x_0$ and $x_1$ are independent with finite second moments, and that $M$ and $t\sim\mathrm{Uniform}(0,1)$ are drawn independently of $(x_0,x_1)$ and of each other.
Let $x_t$ and $u_t$ be defined by Eqs.~\eqref{eq:perturbed_path} and~\eqref{eq:perturbed_velocity}, and let $\bar v(x,t)=\mathbb{E}[u_t\mid x_t=x]$.
Then \emph{the minimizer of Eq.~\eqref{eq:pert_objective} is a velocity field that moves the distribution of $x_t$ from the data distribution to the Gaussian.}
Specifically:
(i) among all functions $v$ used in place of $v_\theta$ in Eq.~\eqref{eq:pert_objective}, the expected squared error is minimized by $\bar v$;
(ii) $x_t$ follows the data distribution at $t=0$ and the Gaussian at $t=1$;
(iii) the distribution of $x_t$ and $\bar v$ satisfy the weak continuity equation: for every $t\in(0,1)$ and every smooth test function $\phi$ that is zero outside a bounded set,
\begin{equation}\label{eq:weak_continuity}
\frac{d}{dt}\mathbb{E}[\phi(x_t)]=\mathbb{E}\!\left[\nabla\phi(x_t)^\top \bar v(x_t,t)\right].
\end{equation}
\end{proposition}

At inference, we draw $x_1\sim\mathcal{N}(0,I)$ and integrate the learned velocity field from $t=1$ to $t=0$ using the standard ODE in Eq.~\eqref{eq:ode_trajectory}, without sampling an unlock field.

%
\subsection{Why Perturbation Should Regularize}\label{subsec:regularization}
Training-time noise is a classical regularizer~\cite{noise_regularization}. Here each sampled clock defines both the state and its velocity target.
Under scarce data, a high-capacity network may recognize the training source $x_0$ underlying an intermediate state.
During training, the network receives only $(x_t,t)$. Even with $x_0$ known, the target $u_t$ can remain ambiguous.
\par
For our hard-clock path, the progress field that produced $x_t$ is hidden.
For $0<t<1$ and at an unlocked spatial location, Eq.~\eqref{eq:perturbed_path} gives $x_1=x_0+(x_t-x_0)/\alpha_t$, while Eq.~\eqref{eq:progress} gives $\rho_t=(1-\alpha_t)/(1-t)$.
These relations apply pixel-wise and are broadcast across channels; substituting into Eq.~\eqref{eq:perturbed_velocity} gives
\begin{equation}\label{eq:target_from_input}
    \begin{aligned}
        u_t
        &=
        \frac{1-\alpha_t}{\alpha_t\,(1-t)}
        \odot\big(x_t-x_{0}\big)
        =
        \frac{x_t-x_0}{t-S}.
    \end{aligned}
\end{equation}
Once $x_t$, $x_0$, and $t$ are given, the only unknown in Eq.~\eqref{eq:target_from_input} is the hidden unlock field $S$.
\par
It remains to check whether $S$ can be inferred.
Consider one unlocked location, and write $x_0$ and $y$ for its source value and its observed value at time $t$, with $y\neq x_0$.
By Eq.~\eqref{eq:target_from_input}, its target is $(y-x_0)/(t-s)$, where $s$ is its unlock time.
The observed value satisfies $y=x_0+(t-s)(x_1-x_0)/(1-s)$, in which both the unlock time $s$ and the noise endpoint $x_1$ are unknown.
On the straight path, $s=0$, so this relation has only one unknown and the target $(y-x_0)/t$ is determined, which permits example-wise fitting.
On the hard-clock path, this one relation cannot fix both unknowns: different pairs of $s$ and $x_1$ produce the same $y$.
These unlock times give different targets, since a later unlock must cover the same displacement $y-x_0$ in less time.
Thus, even knowing $x_0$, $y$, and $t$ does not determine the target velocity.
\paragraph{Target-only noise versus the hard clock.}
Fix the source $x_0$, the noise $x_1$, and the time $t$, and vary only the clock $S$.
For a clock $S$, write $x_t(S)$ for the input, $u_S$ for the target velocity, and $v_S=v_\theta(x_t(S),t)$ for the predicted velocity.
Let $r_S=v_S-u_S$ be the prediction error and $m=\mathbb{E}_S[r_S]$ its mean.
Here $\langle\cdot,\cdot\rangle$ denotes the inner product and $\|a\|_2^2=\langle a,a\rangle$. Squaring $r_S=m+(r_S-m)$ gives
\begin{equation}\label{eq:error_split}
\|r_S\|_2^2=\|m\|_2^2+2\langle m,\,r_S-m\rangle+\|r_S-m\|_2^2.
\end{equation}
Since $m=\mathbb{E}_S[r_S]$, we have $\mathbb{E}_S[r_S-m]=\mathbb{E}_S[r_S]-m=0$.
Because $m$ does not depend on $S$, the cross term averages to $\langle m,\,\mathbb{E}_S[r_S-m]\rangle=0$, and averaging Eq.~\eqref{eq:error_split} over $S$ yields
\begin{equation}\label{eq:mean_variance}
\mathbb{E}_S\|r_S\|_2^2=\|m\|_2^2+\mathbb{E}_S\|r_S-m\|_2^2.
\end{equation}
The second term measures the error variance across clocks.
\par
To express this variance as a comparison between two clocks, draw a second clock $S'$ independently of $S$ from the same distribution.
Squaring the difference $r_S-r_{S'}=(r_S-m)-(r_{S'}-m)$ gives
\begin{equation}\label{eq:pair_split}
\begin{aligned}
\|r_S-r_{S'}\|_2^2
&=\|r_S-m\|_2^2-2\langle r_S-m,\,r_{S'}-m\rangle\\
&\quad+\|r_{S'}-m\|_2^2.
\end{aligned}
\end{equation}
Because $S$ and $S'$ have the same distribution, the first and last terms both average to $\mathbb{E}_S\|r_S-m\|_2^2$.
Because they are independent and, as above, $r_S-m$ and $r_{S'}-m$ each have zero mean, the middle term averages to $\langle\mathbb{E}_S[r_S-m],\,\mathbb{E}_{S'}[r_{S'}-m]\rangle=0$.
Averaging Eq.~\eqref{eq:pair_split} over $S$ and $S'$ therefore gives
\begin{equation}\label{eq:pair_variance}
\mathbb{E}_S\|r_S-m\|_2^2=\tfrac{1}{2}\,\mathbb{E}_{S,S'}\|r_S-r_{S'}\|_2^2.
\end{equation}
Substituting Eq.~\eqref{eq:pair_variance} into Eq.~\eqref{eq:mean_variance} and using $r_S-r_{S'}=(v_S-v_{S'})-(u_S-u_{S'})$, we obtain
\begin{equation}\label{eq:clock_decomposition}
\begin{aligned}
\mathbb{E}_S\|v_S-u_S\|_2^2
&=\big\|\mathbb{E}_S[v_S-u_S]\big\|_2^2\\
&\quad+\tfrac{1}{2}\,\mathbb{E}_{S,S'}\big\|(v_S-v_{S'})-(u_S-u_{S'})\big\|_2^2.
\end{aligned}
\end{equation}
Averaging over $(x_0,x_1,t)$ gives the training loss $\mathcal{L}(\theta)$.
The first term measures how far the prediction, averaged over clocks, deviates from the target.
The second term measures the difference between the change in prediction $v_S-v_{S'}$ and the change in target $u_S-u_{S'}$ when the clock changes.

Comparing with noise added only to the target clarifies the second term.
If the input is kept fixed and only the target is randomized, the network receives the same input every time, so $v_S=v_{S'}$.
The second term then reduces to $\tfrac{1}{2}\,\mathbb{E}_{S,S'}\|u_S-u_{S'}\|_2^2$, which does not depend on $\theta$.
Target-only noise therefore makes training noisier without changing the minimizer, and it places no constraint on how the prediction should change with the input.

Under the hard clock, two clocks give two different inputs, $x_t(S)\neq x_t(S')$.
The change in prediction $v_\theta(x_t(S),t)-v_\theta(x_t(S'),t)$ is then the difference between the network's outputs at these two inputs, which depends on $\theta$.
The second term therefore depends on $\theta$ and does change the minimizer.
We call this term the response constraint. When the clock changes the input, the predicted velocity should change by the same vector as the target velocity.

The training-loss analysis suggests two predictions about generalization under limited data. We test both empirically.
\paragraph{\emph{(P1)}}~Under scarce data, if overfitting dominates, we expect gains in fidelity and coverage against the full-data reference.
\paragraph{\emph{(P2)}}~As data increase, the variance reduction from limiting example-wise fitting may shrink. The resulting gain may then be outweighed by bias from the response constraint and noise in the stochastic gradients (Section~\ref{subsec:crossover}).
\par
Section~\ref{subsec:disentangle} tests this mechanism by removing the clock-induced variation, by drawing the clock once and reusing it, and by sharing one clock across all locations.

%
%
%
\section{Experiments}\label{sec:experiments}

\subsection{Experimental Setup}\label{subsec:setup}
\paragraph{Datasets.} We use $256^2$ FFHQ~\cite{stylegan}, CelebA-HQ~\cite{celeba_hq}, LSUN-Church~\cite{lsun}, and the complete AFHQv2 Cat, Dog, and Wild training splits~\cite{afhqv2,styleganv3} (sizes in Table~\ref{tab:limited}). We keep the 63k/7k FFHQ train--validation split fixed throughout, following the NVAE protocol used by LFM~\cite{nvae,latent_fm}. For FFHQ, CelebA-HQ, and LSUN-Church, all methods use the same nested subsets. AFHQv2 supplies three naturally scarce datasets. Horizontal flips are our only augmentation.

\paragraph{Training and evaluation.} We train an unconditional DiT-L/2~\cite{dit} in latent space (Appendix~A.1). A frozen pretrained Stable Diffusion VAE~\cite{ldm,latent_fm} maps each image to a $4\times32\times32$ latent and decodes generated latents for evaluation. All methods share AdamW (constant learning rate $2\times10^{-4}$, zero weight decay, batch 32, clipping 1.0, EMA 0.9999) unless otherwise specified. We use seed~42 by default and fix $(\tau_{\max},\kappa)=(0.8,2)$ across datasets. Every 10k updates, we evaluate 5k samples against the full-data FID reference and select the lowest proxy FID. Final evaluation uses 50k fresh samples. For flow models (Appendix~A.4), we select checkpoints with 50-step Euler, then set the absolute and relative tolerances to $10^{-5}$ when evaluating with adaptive Dopri5.

\subsection{Limited-Data Image Generation}\label{subsec:limited}
\begin{table}[t]
\centering
\small
\begin{tabular}{@{}lrrrrr@{}}
\toprule
& & \multicolumn{2}{c}{FID $\downarrow$} & \multicolumn{2}{c}{Recall $\uparrow$} \\
\cmidrule(lr){3-4}\cmidrule(lr){5-6}
Dataset & $N$ & FM & Ours & FM & Ours \\
\midrule
\multicolumn{6}{@{}l}{\emph{Limited data}} \\
FFHQ        & 5{,}000 & 18.06 & \textbf{12.79} & 0.236 & \textbf{0.307} \\
CelebA-HQ   & 5{,}000 & 17.50 & \textbf{10.42} & 0.153 & \textbf{0.281} \\
LSUN-Church & 5{,}000 & 18.34 & \textbf{14.27} & 0.199 & \textbf{0.264} \\
AFHQ-Cat    & 5{,}065 & 7.94 & \textbf{6.28} & 0.198 & \textbf{0.276} \\
AFHQ-Dog    & 4{,}678 & 12.95 & \textbf{11.89} & 0.397 & \textbf{0.506} \\
AFHQ-Wild   & 4{,}593 & 4.80 & \textbf{4.07} & 0.170 & \textbf{0.230} \\
\midrule
\multicolumn{6}{@{}l}{\emph{Full datasets}} \\
FFHQ        & 63{,}000  & \textbf{4.80} & 5.67 & \textbf{0.508} & 0.484 \\
CelebA-HQ   & 30{,}000  & 5.27 & \textbf{4.91} & 0.423 & \textbf{0.439} \\
LSUN-Church & 126{,}227 & \textbf{5.17} & 6.37 & \textbf{0.509} & 0.469 \\
\bottomrule
\end{tabular}
\caption{Generation at $256^2$ with limited or full data. Bold marks better scores. AFHQv2 uses full training splits.}
\label{tab:limited}
\end{table}
Table~\ref{tab:limited} tests \emph{(P1)} on constructed 5k subsets and the full AFHQv2 training splits: without per-dataset tuning, ours improves FID and recall in all six scarce settings across faces, scenes, and animals.
At full scale, the advantage shifts to base FM on FFHQ and LSUN-Church. On CelebA-HQ, hard-clock FM still has lower FID and higher recall.
%
\subsection{Data-Quantity Cross-over}\label{subsec:crossover}
\begin{figure*}[t]
\centering
\includegraphics[width=0.82\textwidth]{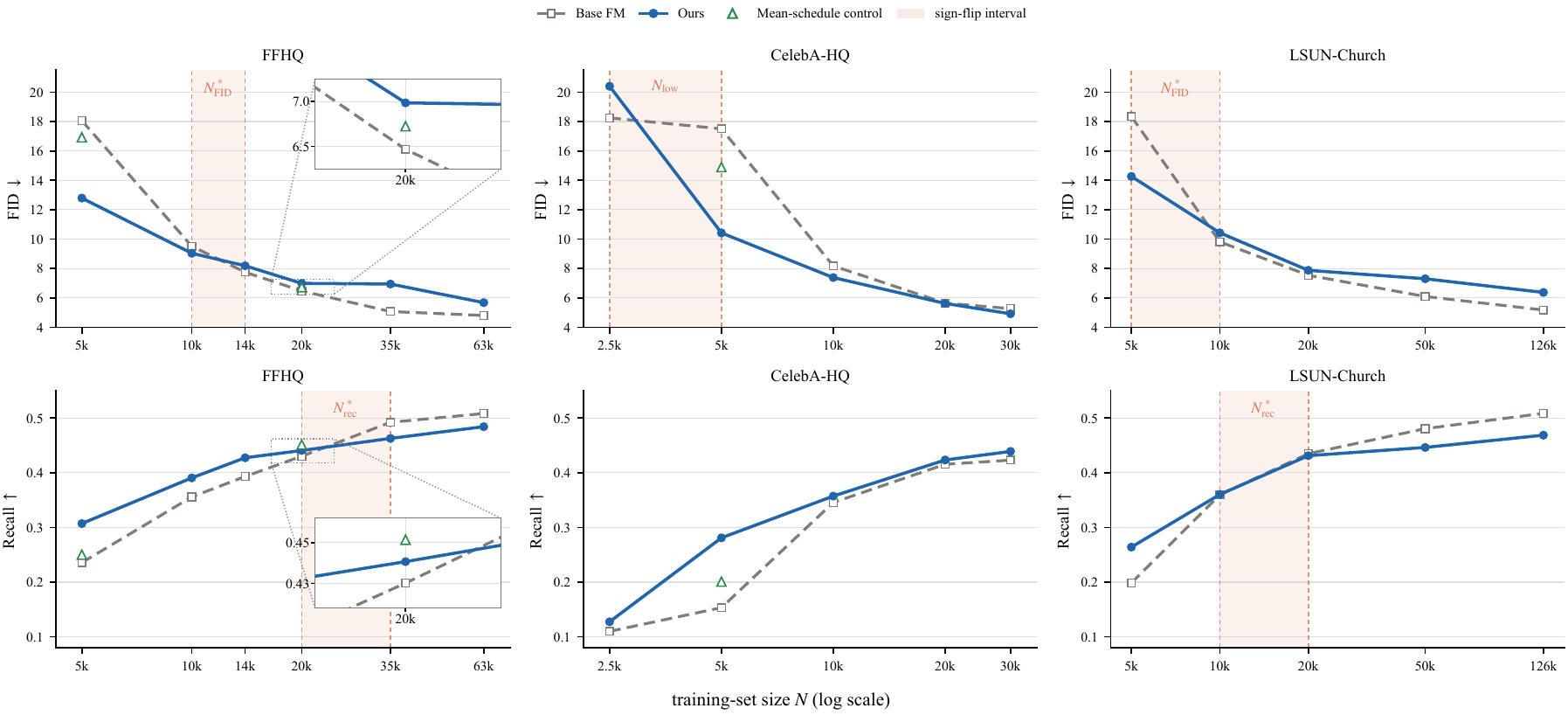}
\caption{FID and recall on nested training subsets (training-set size $N$ on a log scale). Shading marks intervals where the lead changes. On CelebA-HQ, $N_{\mathrm{low}}$ marks the 2.5k--5k interval where hard-clock FM takes the lead in FID while retaining higher recall. Green triangles show the mean-schedule control. Insets zoom in on FFHQ at 20k.}
\label{fig:crossover}
\end{figure*}
We sweep the three datasets because nested subsets vary $N$ while fixing the domain, architecture, and evaluation reference; the AFHQv2 training splits are too small to expose an upper cross-over.
Figure~\ref{fig:crossover} supports both predictions of Section~\ref{subsec:regularization}: ours leads at small $N$, but base FM performs better at larger $N$ on FFHQ and LSUN-Church.
On LSUN-Church, hard-clock FM has lower FID at 5k training images, but base FM has lower FID at 10k.
On FFHQ, base FM takes the lead between 10k and 14k images.
On CelebA-HQ, hard-clock FM still has lower FID at 30k images.
Table~S2 in Appendix~A.5 reports the FID and recall at each size.
This pattern is consistent with the trade-off in Section~\ref{subsec:regularization}. As $N$ grows, limiting example-wise fitting may yield a smaller reduction in estimation variance, while the clock constrains how predicted velocity changes with the state.
\par
Metrics can reverse separately: FFHQ recall reverses after FID, while the LSUN reversals coincide after treating the 10k recall lead of $0.0007$ as a tie.
Only CelebA-HQ shows a lower boundary, where base FM has better FID but worse recall at 2.5k before the ordering reverses by 5k; Section~\ref{subsec:memorization} links this disagreement to replication.
\begin{table}[t]
\centering
\small
\setlength{\tabcolsep}{1mm}
\begin{tabular}{@{}lrrrrrr@{}}
\toprule
& \multicolumn{2}{c}{FFHQ 5k}
& \multicolumn{2}{c}{FFHQ 20k}
& \multicolumn{2}{c}{CelebA-HQ 5k} \\
\cmidrule(lr){2-3}\cmidrule(lr){4-5}\cmidrule(lr){6-7}
Method & FID $\downarrow$ & Rec.\ $\uparrow$
       & FID $\downarrow$ & Rec.\ $\uparrow$
       & FID $\downarrow$ & Rec.\ $\uparrow$ \\
\midrule
Base FM & 18.06 & 0.236 & \textbf{6.47} & 0.430 & 17.50 & 0.153 \\
Mean-schedule & 16.92 & 0.250 & 6.73 & \textbf{0.451} & 14.90 & 0.201 \\
Ours & \textbf{12.79} & \textbf{0.307} & 6.99 & 0.441
     & \textbf{10.42} & \textbf{0.281} \\
\midrule
& \multicolumn{6}{c}{AFHQ-Cat} \\
\cmidrule(lr){2-7}
& \multicolumn{2}{c}{Seed 40}
& \multicolumn{2}{c}{Seed 41}
& \multicolumn{2}{c}{Seed 42} \\
\cmidrule(lr){2-3}\cmidrule(lr){4-5}\cmidrule(lr){6-7}
Method & FID $\downarrow$ & Rec.\ $\uparrow$
       & FID $\downarrow$ & Rec.\ $\uparrow$
       & FID $\downarrow$ & Rec.\ $\uparrow$ \\
\midrule
Base FM & 8.14 & 0.168 & 8.80 & 0.148 & 7.94 & 0.198 \\
Mean-schedule & 9.09 & 0.153 & 7.19 & 0.218 & 8.23 & 0.186 \\
Ours & \textbf{6.08} & \textbf{0.299} & \textbf{6.05} & \textbf{0.290} & \textbf{6.28} & \textbf{0.276} \\
\bottomrule
\end{tabular}
\caption{Mean-schedule control. The upper block uses seed~42; the lower block reports the AFHQ-Cat seed check. Bold marks the best result in each setting.}
\label{tab:disentangle}
\end{table}
%
\subsection{Regularization Controls}\label{subsec:disentangle}
\paragraph{Mean-schedule control.}
At time $t$, our path gives pixels different random progress and rate coefficients.
Because the clock entries are identically distributed, averaging over clock draws gives every location the same scalar mean progress $\bar\alpha(t)$ and mean rate $\bar\rho(t)$: $\mathbb{E}_M[\alpha_t]=\bar\alpha(t)\mathbf{1}$ and $\mathbb{E}_M[\rho_t]=\bar\rho(t)\mathbf{1}$, with $\bar\rho(t)=\tfrac{d}{dt}\bar\alpha(t)$.
As in a scalar noise schedule, the control uses the same coefficients for all samples and pixels. Each pixel retains its own endpoint displacement.

The control path, whose endpoints are fixed by $\bar\alpha(0)=0$ and $\bar\alpha(1)=1$, is
\begin{equation}\label{eq:control_path}
    \begin{aligned}
        x_t^{\mathrm{ctrl}}
        &= \big(1-\bar\alpha(t)\big)\,x_0 + \bar\alpha(t)\,x_1,\\
        u_t^{\mathrm{ctrl}}
        &= \bar\rho(t)\,(x_1-x_0).
    \end{aligned}
\end{equation}
These are the averages of $x_t$ and $u_t$ over clock draws.
The control therefore preserves average timing but removes pixel-wise and sample-wise randomness, so when Eq.~\eqref{eq:clock_decomposition} is applied to the control, its second term is zero: the control trains without the response constraint.
The control is base FM with its time rescheduled from $t$ to $\bar\alpha(t)$: it follows the same straight path between $x_0$ and $x_1$.
The control's difference from base FM therefore comes from its nonlinear time schedule, which changes how training and sampling are spread over time but not the ideal transport path.

\paragraph{Mean-schedule results.}
The mean schedule recovers $22\%$ and $37\%$ of the hard clock's FID gains on FFHQ 5k and CelebA-HQ 5k, respectively (Table~\ref{tab:disentangle}, Figure~\ref{fig:crossover}).
On AFHQ-Cat it improves both metrics over base FM at seed 41 and worsens both at seeds 40 and 42. Even its least favorable seed gives the hard clock lower FID and higher recall than the best tested values for either comparator. On FFHQ 20k, the control gives the best recall and falls between base FM and the hard clock in FID.
\paragraph{Fixed spatial and scalar clocks.}
Hard-clock FM samples a fresh unlock time for each spatial location in each training example. We use two controls to test the effects of resampling and spatial variation separately (Appendix~A.9, Table~S4).

The fixed spatial clock draws one pattern of unlock times and reuses it throughout training. Locations can still unlock at different times, but the pattern stays the same for every training example. At each method's selected checkpoint, hard-clock FM achieves lower FID-50k and higher recall than the fixed spatial clock in all four settings.

The scalar clock draws a fresh unlock time for each training example and shares it across all locations. At the same number of training updates, hard-clock FM achieves lower FID-5k than the scalar clock in all four settings. The scalar clock reaches its selected checkpoints after $2$--$3.9$ times as many updates. At those checkpoints, scalar-clock FID-50k is lower on FFHQ 5k and AFHQ-Cat than with the spatial hard clock. On FFHQ 20k, the spatial clock gives the lower FID.

Together, these results show that resampling the spatial pattern improves both FID and recall over reusing one pattern, and that allowing locations to unlock at different times improves FID at a matched training budget.
\paragraph{Weight-decay comparison.}\label{subsec:wd}
\begin{table}[t]
\centering
\small
\setlength{\tabcolsep}{1.2mm}
\begin{tabular}{@{}lcccc@{}}
\toprule
& \multicolumn{2}{c}{CelebA-HQ 5k} & \multicolumn{2}{c}{AFHQ-Wild} \\
\cmidrule(lr){2-3}\cmidrule(lr){4-5}
& FID $\downarrow$ & Rec.\ $\uparrow$ & FID $\downarrow$ & Rec.\ $\uparrow$ \\
\midrule
\multicolumn{5}{@{}l}{\emph{(a) Base-FM weight-decay sweep}} \\
$\lambda=0$    & 17.50 & 0.153 & 4.80 & 0.170 \\
$\lambda=0.01$ & 18.03 & 0.146 & 5.05 & 0.144 \\
$\lambda=0.05$ & 15.97 & 0.169 & 4.76 & 0.183 \\
$\lambda=0.1$  & 14.99 & 0.195 & \underline{4.72} & 0.199 \\
$\lambda=0.2$  & \underline{14.48} & 0.260 & 5.60 & 0.166 \\
$\lambda=0.3$  & 14.69 & 0.247 & 5.18 & 0.258 \\
\midrule
\multicolumn{5}{@{}l}{\emph{Transfer of $\lambda^\star$ to our path}} \\
Ours, $\lambda{=}0$                 & \textbf{10.42} & 0.281 & 4.07 & 0.230 \\
Ours, $\lambda{=}\lambda^\star$     & 12.76 & \textbf{0.284} & \textbf{3.90} & \textbf{0.284} \\
\bottomrule
\end{tabular}
\caption{Weight-decay control. The base-FM sweep selects $\lambda^\star$ by FID (underlined), then transfers it to ours without retuning. Bold marks the best result per metric and dataset.}
\label{tab:wd}
\end{table}
Because the hard clock is proposed as a regularizer, we test whether a standard capacity penalty can replace or complement it by comparing weight decay~\cite{weight_decay_generalization} on CelebA-HQ 5k and the full AFHQ-Wild training split.
For each dataset, $\lambda^\star$ minimizes base-FM FID over $\{0,0.01,0.05,0.1,0.2,0.3\}$ and is transferred to ours without retuning (Table~\ref{tab:wd}); Table~\ref{tab:limited} retains $\lambda=0$.
Under this transfer protocol, the hard clock at $\lambda=0$ outperforms the FID-selected base-FM setting on both metrics in both datasets.
The benefit of transferring $\lambda^\star$ depends on the metric and dataset. It worsens CelebA-HQ FID but improves both FID and recall on AFHQ-Wild.
%
\subsection{Comparison with Related Methods}\label{subsec:related_methods}
Latent-noise SI~\cite{stochasitc_interpolants} adds Gaussian noise to intermediate states, which can move them off the segment between paired endpoints. CDC-FM~\cite{cdc_fm} smooths empirical data endpoints using local latent covariance. Our hard clock preserves each location's endpoint segment and randomizes when motion begins. We retrain all flow models under the same training and evaluation protocol (Table~\ref{tab:related_methods}).

On CelebA-HQ 5k, hard-clock FM achieves the lowest FID among the flow models (10.42, versus 10.74 for SI at scale 0.5 and 15.47 for CDC-FM). Its recall is 0.281, close to the highest value of 0.282 for SI at scale 1.0. On AFHQ-Cat, hard-clock FM improves on CDC-FM in both FID (6.28 versus 9.11) and recall (0.276 versus 0.159). SI at scale 1.0 leads there with FID 6.22 and recall 0.285. In a separate matched DDPM comparison, SDA's shifted auxiliary diffusion path~\cite{shifted_data_augmentation} improves both metrics.

\begin{table}[t]
\centering
\small
\setlength{\tabcolsep}{1.2mm}
\begin{tabular}{@{}lrrrrrr@{}}
\toprule
&\multicolumn{3}{c}{CelebA-HQ 5k}&\multicolumn{3}{c}{AFHQ-Cat}\\
\cmidrule(lr){2-4}\cmidrule(lr){5-7}
Method & FID & Rec. & NR & FID & Rec. & NR \\
\midrule
Base FM    & 17.50 & .153 & .28 & 7.94 & .198 & .02 \\
SI $0.5$   & 10.74 & .269 & .06 & 6.64 & .273 & .00 \\
SI $1.0$   & 11.23 & \textbf{.282} & .02 & \textbf{6.22} & \textbf{.285} & .01 \\
CDC-FM     & 15.47 & .189 & .07 & 9.11 & .159 & .00 \\
Ours       & \textbf{10.42} & .281 & .00 & 6.28 & .276 & .00 \\
\midrule
DDPM       & 25.45 & .310 & .07 & & & \\
$+$ SDA    & \textbf{24.98} & \textbf{.390} & .02 & & & \\
\bottomrule
\end{tabular}
\caption{Matched retraining within each framework. NR is the percentage of 50k generated samples whose LPIPS distance to the nearest training image falls below $0.2$.}
\label{tab:related_methods}
\end{table}
\begin{figure}[t]
\centering
\includegraphics[width=\linewidth]{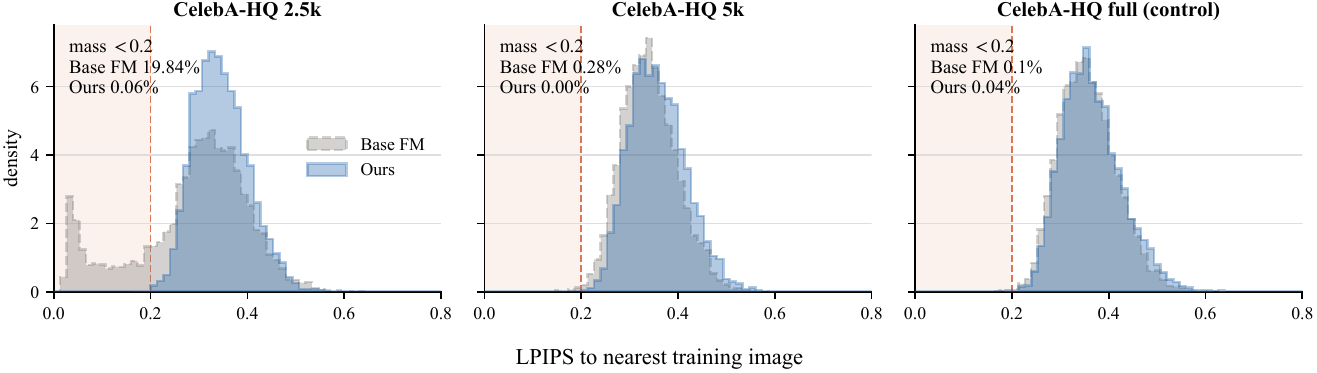}
\caption{LPIPS distance to the nearest retrieved training image on CelebA-HQ. A pronounced near-replica mode appears only for base FM on the 2.5k subset.}
\label{fig:memorization}
\end{figure}
\begin{figure}[t]
\centering
\begin{subfigure}{\linewidth}
    \centering
    \includegraphics[width=\linewidth]{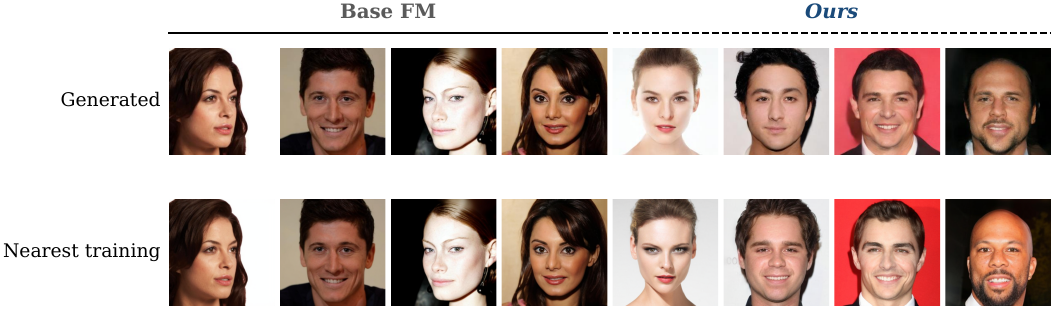}
    \caption{Generated sample $\rightarrow$ nearest training image.}
    \label{fig:nn_pairs_a}
\end{subfigure}

\begin{subfigure}{\linewidth}
    \centering
    \includegraphics[width=\linewidth]{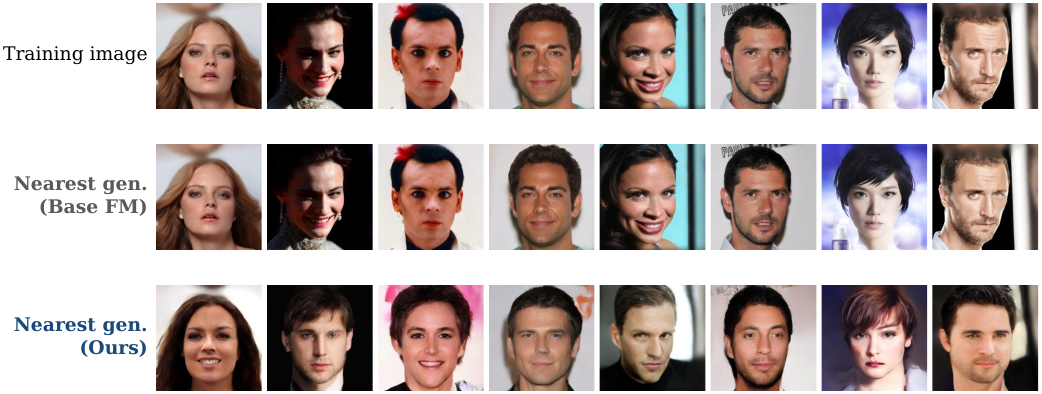}
    \caption{Training image $\rightarrow$ nearest generated sample.}
    \label{fig:nn_pairs_b}
\end{subfigure}
\caption{Bidirectional retrieval on CelebA-HQ 2.5k. Base FM matches are nearly identical in identity and composition in both directions. Hard-clock matches are visibly distinct.}
\label{fig:nn_pairs}
\end{figure}
%
\subsection{Memorization Analysis}\label{subsec:memorization}
We focus on CelebA-HQ 2.5k, the only point where base FM has better FID but worse recall, and retrieve the 16 nearest training candidates to each of $50{,}000$ generations in VGG-16 space before reranking them with LPIPS~\cite{lpips}.
This retrieval-based diagnostic follows diffusion-replication analyses~\cite{data_copy_ddpm,training_data_copy_ddpm} and serves as a targeted empirical analysis rather than the exhaustive or formal copying tests of~\cite{ev_gm,data_copy_gm}. We count a generation as a near-replica if its LPIPS distance to the nearest retrieved training image is below $0.2$.

At 2.5k, base FM has a bimodal distance distribution with $19.84\%$ below LPIPS $0.2$, versus $0.06\%$ for ours (Figure~\ref{fig:memorization}).
At the stricter cutoff of $0.1$, the rates are $11.5\%$ for base FM and $0\%$ for ours. At $0.3$, they rise to $45.7\%$ and $22.5\%$, respectively (Appendix~C.3, Table~S7).
Figure~\ref{fig:nn_pairs_a} starts from generated samples and retrieves the nearest training image, testing whether individual outputs reproduce training instances.
Figure~\ref{fig:nn_pairs_b} reverses the retrieval: it starts from training images and finds the nearest generated sample, testing whether particular training instances reappear in the generated set.
Base FM produces near-identical matches in identity and composition in both tests, while ours produces visibly distinct matches.
At the default cutoff of $0.2$, all rates at 5k and full scale are at most $0.28\%$, so only the 2.5k mode matches the FID--recall disagreement.
Thus the 2.5k lower boundary has a metric explanation: base FM's near-replicas can lower FID while covering little of the full distribution, whereas ours avoids this mode and attains higher recall.
%
\subsection{Training Dynamics and Overfitting}\label{subsec:dynamics}
\begin{figure}[t]
\centering
\includegraphics[width=\linewidth]{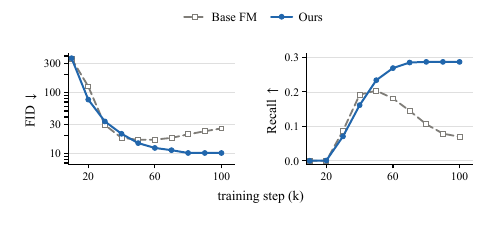}
\caption{CelebA-HQ 5k training dynamics. We evaluate each displayed checkpoint on $50{,}000$ samples and select checkpoints separately by proxy FID on $5{,}000$ samples.}
\label{fig:dynamics}
\end{figure}
Memorization is distinct from overfitting and may evade simple nearest-neighbor tests~\cite{memorization_pm}.
We use distributional overfitting to describe full-distribution FID or recall degradation alongside near-replica rates at the detection floor; CelebA-HQ 5k exhibits this pattern.
Figure~\ref{fig:dynamics} shows that base FM's FID and recall deteriorate after its optimum. Hard-clock FM improves for longer and stays near its best FID and recall across a wider range of checkpoints.

%
%
\section{Conclusion}\label{sec:conclusion}
We introduced hard-clock FM, which perturbs the training path with hidden, spatially asynchronous unlock times while keeping the endpoints, the squared-error loss form, the architecture, and the sampler.
The resulting path remains a valid FM path, its target stays ambiguous even when the source is known, and its training loss contains a response constraint that ties changes in the predicted velocity to changes in the target.
Empirically, hard-clock FM improves FID and recall in all six limited-data settings and is competitive with latent-noise SI; the controls indicate that the gain does not come from the average schedule alone and depends on resampling the clock.
The advantage shrinks or reverses as the training set grows.
Our analysis concerns the training loss, so its link to generalization rests on experiments; the cross-over points come from a single-seed sweep, and near-replication complicates FID on the smallest CelebA-HQ subset.

\section*{Acknowledgments}
This work was supported by the Korea government(MSIT): IITP-RS-2021-II211341 and  NRF-RS-2025-14832999(FY2025).

{\small\bibliography{aaai2027}}

@article{ddpm,
  title={Denoising diffusion probabilistic models},
  author={Ho, Jonathan and Jain, Ajay and Abbeel, Pieter},
  journal={Advances in neural information processing systems},
  volume={33},
  pages={6840--6851},
  year={2020}
}

@article{sde_generative_model,
  title={Score-based generative modeling through stochastic differential equations},
  author={Song, Yang and Sohl-Dickstein, Jascha and Kingma, Diederik P and Kumar, Abhishek and Ermon, Stefano and Poole, Ben},
  journal={arXiv preprint arXiv:2011.13456},
  year={2020}
}

@article{elucidating_ddpm,
  title={Elucidating the design space of diffusion-based generative models},
  author={Karras, Tero and Aittala, Miika and Aila, Timo and Laine, Samuli},
  journal={Advances in neural information processing systems},
  volume={35},
  pages={26565--26577},
  year={2022}
}

@inproceedings{ldm,
  title={High-resolution image synthesis with latent diffusion models},
  author={Rombach, Robin and Blattmann, Andreas and Lorenz, Dominik and Esser, Patrick and Ommer, Bj{\"o}rn},
  booktitle={Proceedings of the IEEE/CVF conference on computer vision and pattern recognition},
  pages={10684--10695},
  year={2022}
}

@article{heat_dissipation,
  title={Generative modelling with inverse heat dissipation},
  author={Rissanen, Severi and Heinonen, Markus and Solin, Arno},
  journal={arXiv preprint arXiv:2206.13397},
  year={2022}
}

@article{blur_ddpm,
  title={Blurring diffusion models},
  author={Hoogeboom, Emiel and Salimans, Tim},
  journal={arXiv preprint arXiv:2209.05557},
  year={2022}
}

@article{fourier_ddpm,
  title={A fourier space perspective on diffusion models},
  author={Falck, Fabian and Pandeva, Teodora and Zahirnia, Kiarash and Lawrence, Rachel and Turner, Richard and Meeds, Edward and Zazo, Javier and Karmalkar, Sushrut},
  journal={arXiv preprint arXiv:2505.11278},
  year={2025}
}

@inproceedings{sit,
  title={Sit: Exploring flow and diffusion-based generative models with scalable interpolant transformers},
  author={Ma, Nanye and Goldstein, Mark and Albergo, Michael S and Boffi, Nicholas M and Vanden-Eijnden, Eric and Xie, Saining},
  booktitle={European Conference on Computer Vision},
  pages={23--40},
  year={2024},
  organization={Springer}
}

@article{fm,
  title={Flow matching for generative modeling},
  author={Lipman, Yaron and Chen, Ricky TQ and Ben-Hamu, Heli and Nickel, Maximilian and Le, Matt},
  journal={arXiv preprint arXiv:2210.02747},
  year={2022}
}

@article{rectified_flow,
  title={Flow straight and fast: Learning to generate and transfer data with rectified flow},
  author={Liu, Xingchao and Gong, Chengyue and Liu, Qiang},
  journal={arXiv preprint arXiv:2209.03003},
  year={2022}
}

@article{stochastic_fm,
  title={Building normalizing flows with stochastic interpolants},
  author={Albergo, Michael S and Vanden-Eijnden, Eric},
  journal={arXiv preprint arXiv:2209.15571},
  year={2022}
}

@article{stochasitc_interpolants,
  title={Stochastic interpolants: A unifying framework for flows and diffusions},
  author={Albergo, Michael and Boffi, Nicholas M and Vanden-Eijnden, Eric},
  journal={Journal of Machine Learning Research},
  volume={26},
  number={209},
  pages={1--80},
  year={2025}
}

@article{multisample_fm,
  title={Multisample flow matching: Straightening flows with minibatch couplings},
  author={Pooladian, Aram-Alexandre and Ben-Hamu, Heli and Domingo-Enrich, Carles and Amos, Brandon and Lipman, Yaron and Chen, Ricky TQ},
  journal={arXiv preprint arXiv:2304.14772},
  year={2023}
}

@article{normalize_flow,
  title={Normalizing flows for probabilistic modeling and inference},
  author={Papamakarios, George and Nalisnick, Eric and Rezende, Danilo Jimenez and Mohamed, Shakir and Lakshminarayanan, Balaji},
  journal={Journal of Machine Learning Research},
  volume={22},
  number={57},
  pages={1--64},
  year={2021}
}

@article{minibatch_fm,
  title={Improving and generalizing flow-based generative models with minibatch optimal transport},
  author={Tong, Alexander and Fatras, Kilian and Malkin, Nikolay and Huguet, Guillaume and Zhang, Yanlei and Rector-Brooks, Jarrid and Wolf, Guy and Bengio, Yoshua},
  journal={arXiv preprint arXiv:2302.00482},
  year={2023}
}

@article{latent_fm,
  title={Flow matching in latent space},
  author={Dao, Quan and Phung, Hao and Nguyen, Binh and Tran, Anh},
  journal={arXiv preprint arXiv:2307.08698},
  year={2023}
}

@inproceedings{scaling_rf,
  title={Scaling rectified flow transformers for high-resolution image synthesis},
  author={Esser, Patrick and Kulal, Sumith and Blattmann, Andreas and Entezari, Rahim and M{\"u}ller, Jonas and Saini, Harry and Levi, Yam and Lorenz, Dominik and Sauer, Axel and Boesel, Frederic and others},
  booktitle={Forty-first international conference on machine learning},
  year={2024}
}

@article{lipschitz_schedule,
  title={Lipschitz-guided design of interpolation schedules in generative models},
  author={Chen, Yifan and Vanden-Eijnden, Eric and Xu, Jiawei},
  journal={arXiv preprint arXiv:2509.01629},
  year={2025}
}

@article{asyncvla,
  title={AsyncVLA: Asynchronous Flow Matching for Vision-Language-Action Models},
  author={Jiang, Yuhua and Cheng, Shuang and Ding, Yan and Gao, Feifei and Qi, Biqing},
  journal={arXiv preprint arXiv:2511.14148},
  year={2025}
}

@article{Combostoc,
  title={Combostoc: Combinatorial stochasticity for diffusion generative models},
  author={Xu, Rui and Wang, Jiepeng and Pan, Hao and Liu, Yang and Tong, Xin and Xin, Shiqing and Tu, Changhe and Komura, Taku and Wang, Wenping},
  journal={arXiv preprint arXiv:2405.13729},
  year={2024}
}

@article{asynchronous_ddpm,
  title={Asynchronous Denoising Diffusion Models for Aligning Text-to-Image Generation},
  author={Hu, Zijing and Tong, Yunze and Zhang, Fengda and Yuan, Junkun and Xiao, Jun and Kuang, Kun},
  journal={arXiv preprint arXiv:2510.04504},
  year={2025}
}

@article{diffusion_forcing,
  title={Diffusion forcing: Next-token prediction meets full-sequence diffusion},
  author={Chen, Boyuan and Mart{\'\i} Mons{\'o}, Diego and Du, Yilun and Simchowitz, Max and Tedrake, Russ and Sitzmann, Vincent},
  journal={Advances in Neural Information Processing Systems},
  volume={37},
  pages={24081--24125},
  year={2024}
}

@article{rolling_diffusion,
  title={Rolling diffusion models},
  author={Ruhe, David and Heek, Jonathan and Salimans, Tim and Hoogeboom, Emiel},
  journal={arXiv preprint arXiv:2402.09470},
  year={2024}
}

@inproceedings{ode_trajectory,
  title={Minimizing trajectory curvature of ode-based generative models},
  author={Lee, Sangyun and Kim, Beomsu and Ye, Jong Chul},
  booktitle={International Conference on Machine Learning},
  pages={18957--18973},
  year={2023},
  organization={PMLR}
}

@article{Elucidating_path_fm,
  title={Elucidating the design choice of probability paths in flow matching for forecasting},
  author={Lim, Soon Hoe and Wang, Yijin and Yu, Annan and Hart, Emma and Mahoney, Michael W and Li, Xiaoye S and Erichson, N Benjamin},
  journal={arXiv preprint arXiv:2410.03229},
  year={2024}
}

@article{cdc_fm,
  title={Carr$\backslash$'e du champ flow matching: better quality-generalisation tradeoff in generative models},
  author={Bamberger, Jacob and Jones, Iolo and Duncan, Dennis and Bronstein, Michael M and Vandergheynst, Pierre and Gosztolai, Adam},
  journal={arXiv preprint arXiv:2510.05930},
  year={2025}
}

@inproceedings{few_shot_gan,
  title={Towards faster and stabilized gan training for high-fidelity few-shot image synthesis},
  author={Liu, Bingchen and Zhu, Yizhe and Song, Kunpeng and Elgammal, Ahmed},
  booktitle={International conference on learning representations},
  year={2020}
}

@article{projected_gan,
  title={Projected gans converge faster},
  author={Sauer, Axel and Chitta, Kashyap and M{\"u}ller, Jens and Geiger, Andreas},
  journal={Advances in Neural Information Processing Systems},
  volume={34},
  pages={17480--17492},
  year={2021}
}

@inproceedings{limted_data_gan,
  title={On leveraging pretrained GANs for generation with limited data},
  author={Zhao, Miaoyun and Cong, Yulai and Carin, Lawrence},
  booktitle={International Conference on Machine Learning},
  pages={11340--11351},
  year={2020},
  organization={PMLR}
}

@article{styleganv3,
  title={Alias-free generative adversarial networks},
  author={Karras, Tero and Aittala, Miika and Laine, Samuli and H{\"a}rk{\"o}nen, Erik and Hellsten, Janne and Lehtinen, Jaakko and Aila, Timo},
  journal={Advances in neural information processing systems},
  volume={34},
  pages={852--863},
  year={2021}
}

@article{ode,
  title={Neural ordinary differential equations},
  author={Chen, Ricky TQ and Rubanova, Yulia and Bettencourt, Jesse and Duvenaud, David K},
  journal={Advances in neural information processing systems},
  volume={31},
  year={2018}
}

@article{precision_recall,
  title={Improved precision and recall metric for assessing generative models},
  author={Kynk{\"a}{\"a}nniemi, Tuomas and Karras, Tero and Laine, Samuli and Lehtinen, Jaakko and Aila, Timo},
  journal={Advances in neural information processing systems},
  volume={32},
  year={2019}
}

@article{fid_heusel,
  title={Gans trained by a two time-scale update rule converge to a local nash equilibrium},
  author={Heusel, Martin and Ramsauer, Hubert and Unterthiner, Thomas and Nessler, Bernhard and Hochreiter, Sepp},
  journal={Advances in neural information processing systems},
  volume={30},
  year={2017}
}

@inproceedings{lpips,
  title={The unreasonable effectiveness of deep features as a perceptual metric},
  author={Zhang, Richard and Isola, Phillip and Efros, Alexei A and Shechtman, Eli and Wang, Oliver},
  booktitle={Proceedings of the IEEE conference on computer vision and pattern recognition},
  pages={586--595},
  year={2018}
}

@article{celeba_hq,
  title={Progressive growing of gans for improved quality, stability, and variation},
  author={Karras, Tero and Aila, Timo and Laine, Samuli and Lehtinen, Jaakko},
  journal={arXiv preprint arXiv:1710.10196},
  year={2017}
}

@article{lsun,
  title={Lsun: Construction of a large-scale image dataset using deep learning with humans in the loop},
  author={Yu, Fisher and Seff, Ari and Zhang, Yinda and Song, Shuran and Funkhouser, Thomas and Xiao, Jianxiong},
  journal={arXiv preprint arXiv:1506.03365},
  year={2015}
}

@inproceedings{afhqv2,
  title={Stargan v2: Diverse image synthesis for multiple domains},
  author={Choi, Yunjey and Uh, Youngjung and Yoo, Jaejun and Ha, Jung-Woo},
  booktitle={Proceedings of the IEEE/CVF conference on computer vision and pattern recognition},
  pages={8188--8197},
  year={2020}
}

@inproceedings{stylegan,
  title={A style-based generator architecture for generative adversarial networks},
  author={Karras, Tero and Laine, Samuli and Aila, Timo},
  booktitle={Proceedings of the IEEE/CVF conference on computer vision and pattern recognition},
  pages={4401--4410},
  year={2019}
}

@article{nvae,
  title={NVAE: A deep hierarchical variational autoencoder},
  author={Vahdat, Arash and Kautz, Jan},
  journal={Advances in neural information processing systems},
  volume={33},
  pages={19667--19679},
  year={2020}
}

@article{u2-net,
  title={U2-Net: Going deeper with nested U-structure for salient object detection},
  author={Qin, Xuebin and Zhang, Zichen and Huang, Chenyang and Dehghan, Masood and Zaiane, Osmar R and Jagersand, Martin},
  journal={Pattern recognition},
  volume={106},
  pages={107404},
  year={2020},
  publisher={Elsevier}
}

@inproceedings{dit,
  title={Scalable diffusion models with transformers},
  author={Peebles, William and Xie, Saining},
  booktitle={Proceedings of the IEEE/CVF international conference on computer vision},
  pages={4195--4205},
  year={2023}
}

@article{styleganada,
  title={Training generative adversarial networks with limited data},
  author={Karras, Tero and Aittala, Miika and Hellsten, Janne and Laine, Samuli and Lehtinen, Jaakko and Aila, Timo},
  journal={Advances in neural information processing systems},
  volume={33},
  pages={12104--12114},
  year={2020}
}

@article{diffaug,
  title={Differentiable augmentation for data-efficient gan training},
  author={Zhao, Shengyu and Liu, Zhijian and Lin, Ji and Zhu, Jun-Yan and Han, Song},
  journal={Advances in neural information processing systems},
  volume={33},
  pages={7559--7570},
  year={2020}
}

@article{geometric_regualrization_fm,
  title={Implicit geometric regularization in flow matching via density weighted Stein operators},
  author={Eguchi, Shinto},
  journal={arXiv preprint arXiv:2512.23956},
  year={2025}
}

@inproceedings{regualrization_ad_net,
  title={Regularizing generative adversarial networks under limited data},
  author={Tseng, Hung-Yu and Jiang, Lu and Liu, Ce and Yang, Ming-Hsuan and Yang, Weilong},
  booktitle={Proceedings of the IEEE/CVF conference on computer vision and pattern recognition},
  pages={7921--7931},
  year={2021}
}

@article{noise_regularization,
  title={Training with noise is equivalent to Tikhonov regularization},
  author={Bishop, Chris M},
  journal={Neural computation},
  volume={7},
  number={1},
  pages={108--116},
  year={1995},
  publisher={MIT Press}
}

@article{weight_decay_generalization,
  title={A simple weight decay can improve generalization},
  author={Krogh, Anders and Hertz, John},
  journal={Advances in neural information processing systems},
  volume={4},
  year={1991}
}

@article{nontransferable_limited_data,
  title={Deep generative modeling on limited data with regularization by nontransferable pre-trained models},
  author={Zhong, Yong and Liu, Hongtao and Liu, Xiaodong and Bao, Fan and Shen, Weiran and Li, Chongxuan},
  journal={arXiv preprint arXiv:2208.14133},
  year={2022}
}

@inproceedings{wild_diffusion,
  title={WILD-Diffusion: A WDRO Inspired Training Method for Diffusion Models under Limited Data},
  author={Wang, Xianglu and Zhang, Wanlin and Ding, Hu},
  booktitle={The Fourteenth International Conference on Learning Representations},
  year={2026}
}

@inproceedings{ld_diffusion,
  title={Training diffusion-based generative models with limited data},
  author={Zhang, Zhaoyu and Hua, Yang and Sun, Guanxiong and Wang, Hui and McLoone, Se{\'a}n},
  booktitle={Forty-second International Conference on Machine Learning},
  year={2025}
}

@article{shifted_data_augmentation,
  title={Regularization for Unconditional Image Diffusion Models via Shifted Data Augmentation},
  author={Nakamura, Kensuke and Sohn, Bong-Soo and Korman, Simon and Hong, Byung-Woo},
  journal={IEEE Access},
  year={2025},
  publisher={IEEE}
}

@inproceedings{Shiftddpms,
  title={Shiftddpms: Exploring conditional diffusion models by shifting diffusion trajectories},
  author={Zhang, Zijian and Zhao, Zhou and Yu, Jun and Tian, Qi},
  booktitle={Proceedings of the AAAI Conference on Artificial Intelligence},
  volume={37},
  number={3},
  pages={3552--3560},
  year={2023}
}

@inproceedings{ev_gm,
  title={A three sample hypothesis test for evaluating generative models},
  author={Meehan, Casey and Chaudhuri, Kamalika and Dasgupta, Sanjoy},
  booktitle={International Conference on Artificial Intelligence and Statistics},
  pages={3546--3556},
  year={2020},
  organization={PMLR}
}

@inproceedings{data_copy_gm,
  title={Data-copying in generative models: a formal framework},
  author={Bhattacharjee, Robi and Dasgupta, Sanjoy and Chaudhuri, Kamalika},
  booktitle={International Conference on Machine Learning},
  pages={2364--2396},
  year={2023},
  organization={PMLR}
}

@article{memorization_pm,
  title={On memorization in probabilistic deep generative models},
  author={van den Burg, Gerrit and Williams, Chris},
  journal={Advances in neural information processing systems},
  volume={34},
  pages={27916--27928},
  year={2021}
}

@inproceedings{data_copy_ddpm,
  title={Diffusion art or digital forgery? investigating data replication in diffusion models},
  author={Somepalli, Gowthami and Singla, Vasu and Goldblum, Micah and Geiping, Jonas and Goldstein, Tom},
  booktitle={Proceedings of the IEEE/CVF conference on computer vision and pattern recognition},
  pages={6048--6058},
  year={2023}
}

@inproceedings{training_data_copy_ddpm,
  title={Extracting training data from diffusion models},
  author={Carlini, Nicolas and Hayes, Jamie and Nasr, Milad and Jagielski, Matthew and Sehwag, Vikash and Tramer, Florian and Balle, Borja and Ippolito, Daphne and Wallace, Eric},
  booktitle={32nd USENIX security symposium (USENIX Security 23)},
  pages={5253--5270},
  year={2023}
}

@inproceedings{memorization_ddpm,
  title={Detecting, explaining, and mitigating memorization in diffusion models},
  author={Wen, Yuxin and Liu, Yuchen and Chen, Chen and Lyu, Lingjuan},
  booktitle={The Twelfth International Conference on Learning Representations},
  year={2024}
}

@inproceedings{memorization_free_ddpm,
  title={Towards memorization-free diffusion models},
  author={Chen, Chen and Liu, Daochang and Xu, Chang},
  booktitle={Proceedings of the IEEE/CVF Conference on Computer Vision and Pattern Recognition},
  pages={8425--8434},
  year={2024}
}

@inproceedings{memorization_measure_ddpm,
  title={An Inversion-based Measure of Memorization for Diffusion Models},
  author={Ma, Zhe and Li, Qingming and Zhang, Xuhong and Du, Tianyu and Lin, Ruixiao and Wang, Zonghui and Ji, Shouling and Chen, Wenzhi},
  booktitle={Proceedings of the IEEE/CVF International Conference on Computer Vision},
  pages={16959--16969},
  year={2025}
}

@inproceedings{fg_bg_memorization_ddpm,
  title={Demystifying foreground-background memorization in diffusion models},
  author={Di, Jimmy Z and Lu, Yiwei and Yu, Yaoliang and Kamath, Gautam and Dziedzic, Adam and Boenisch, Franziska},
  booktitle={Proceedings of the AAAI Conference on Artificial Intelligence},
  volume={40},
  number={25},
  pages={20763--20771},
  year={2026}
}

\end{document}


\maketitle

\setcounter{figure}{0}
\setcounter{table}{0}
\setcounter{equation}{0}
\renewcommand{\thefigure}{S\arabic{figure}}
\renewcommand{\thetable}{S\arabic{table}}
\renewcommand{\theequation}{S\arabic{equation}}

\section*{Overview}

Appendix~\ref{supp:sec:experimental-details} gives the training and
evaluation protocols, the data-quantity and clock-parameter sweeps, the
learning curves, and the clock controls. Appendix~\ref{supp:sec:unlock-variants}
compares unlock fields. Appendix~\ref{supp:sec:memorization} gives the
retrieval validation, examples in both retrieval directions, and the
LPIPS-cutoff results.

\appendix

\section{Experiments and Additional Results}
\label{supp:sec:experimental-details}

\subsection{Data, Latents, and Model}
\label{supp:subsec:data-model}

Experiments use unconditional \(256\times256\) FFHQ, CelebA-HQ,
LSUN-Church, and AFHQv2 Cat, Dog, and Wild
datasets~\cite{stylegan,celeba_hq,lsun,afhqv2,styleganv3}.  AFHQ uses all
\(5{,}065\), \(4{,}678\), and \(4{,}593\) training images in the respective
domains.  FFHQ follows the fixed NVAE split used by
LFM~\cite{nvae,latent_fm}: \(63{,}000\) training and \(7{,}000\) validation
images.

For FFHQ, CelebA-HQ, and LSUN-Church, one seed-42 permutation defines nested
subsets by prefixes.  The tested sizes are summarized below.
\begin{center}
\small
\setlength{\tabcolsep}{4pt}
\begin{tabular}{@{}ll@{}}
FFHQ & 5k, 10k, 14k, 20k, 35k, 63k \\
CelebA-HQ & 2.5k, 5k, 10k, 20k, 30k \\
LSUN-Church & 5k, 10k, 20k, 50k, 126,227 \\
\end{tabular}
\end{center}
All methods use identical subsets, while evaluation uses the full target
dataset.

We use the frozen Stable Diffusion VAE
\path{stabilityai/sd-vae-ft-mse}~\cite{ldm,latent_fm}.  It encodes images
into \(4\times32\times32\) latents with scale \(0.18215\).
Images are resized and cropped to \(256\times256\). Horizontal flipping is
the only augmentation shared by all methods. The additional rotations used
by the SDA baseline are described in Appendix~\ref{supp:subsec:additional-baselines}.
The velocity network is an
unconditional DiT-L/2~\cite{dit} with 457 million parameters, depth \(24\), width \(1024\), patch size
\(2\), \(16\) heads, and MLP ratio \(4\).  It receives only \((x_t,t)\);
the unlock field is hidden.

\subsection{Path and Optimization}
\label{supp:subsec:path-optimization}

Every update draws \(x_1\sim\mathcal{N}(0,I)\) and
\(t\sim\operatorname{Uniform}[0,1]\).  Base FM uses
\[
    x_t=(1-t)x_0+t x_1,
    \qquad
    u_t=x_1-x_0.
\]
Hard-clock FM uses Eqs.~(5)--(8) of the main paper with
\[
    S=\tau_{\max}M^{\odot\kappa},
    \qquad (\tau_{\max},\kappa)=(0.8,2).
\]

\begin{figure*}[!t]
\centering
\includegraphics[width=\textwidth]{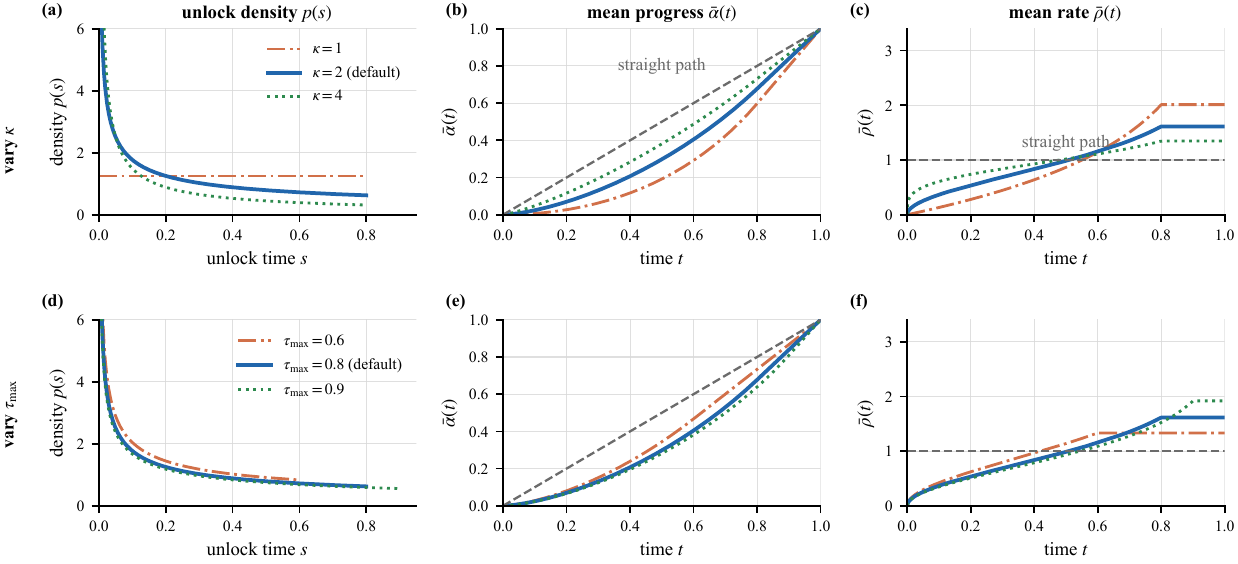}
\caption{Unlock density, mean progress, and mean rate.  The top row varies
\(\kappa\) at \(\tau_{\max}=0.8\); the bottom row varies \(\tau_{\max}\) at
\(\kappa=2\).  The default \((0.8,2)\) is blue.}
\label{supp:fig:mean-schedule}
\end{figure*}

Figure~\ref{supp:fig:mean-schedule} shows how the tested clock parameters
affect the unlock-time density, mean progress, and mean rate.

All principal runs use seed \(42\), batch size \(32\), and AdamW with
constant learning rate \(2\times10^{-4}\),
\((\beta_1,\beta_2)=(0.9,0.999)\), \(\epsilon=10^{-8}\), zero weight decay,
gradient-norm clipping at \(1.0\), and EMA decay \(0.9999\).

\subsection{CDC-FM and Shifted Data-Augmentation Baselines}
\label{supp:subsec:additional-baselines}

Carr\'e du Champ Flow Matching (CDC-FM)~\cite{cdc_fm} is evaluated on the fixed CelebA-HQ 5k subset and the full AFHQ-Cat
training set.  The matched Base DDPM and DDPM+SDA comparison is evaluated on
CelebA-HQ 5k.  Within every comparison, all methods use the same source
indices and full-data evaluation reference (Table~\ref{supp:tab:additional-baseline-config}).

\paragraph{CDC-FM path.}
We adapt CDC-FM to the same
latent DiT-L/2 pipeline.  Training endpoints are sampled from the VAE
posterior,
\begin{equation}
    x_0
    =
    0.18215\left(\mu+\sigma\odot\xi\right),
    \qquad \xi\sim\mathcal{N}(0,I),
    \label{supp:eq:posterior-latent}
\end{equation}
while CDC geometry is estimated from the deterministic scaled posterior mean
\(m_i=0.18215\mu_i\).  Original and horizontally flipped images are treated
as separate augmented examples.

Let \(\Gamma_i\) be the low-rank CDC covariance for the selected example and
\(G_i=\Gamma_i^{1/2}\).  Using the same Gaussian endpoint \(x_1\) in the
isotropic and geometric terms, our data-to-noise convention is
\begin{align}
    x_t^{\mathrm{CDC}}
    &=(1-t)x_0+t x_1+(1-t)G_i x_1,
    \nonumber\\
    u_t^{\mathrm{CDC}}
    &=x_1-x_0-G_i x_1.
    \label{supp:eq:cdcfm-path}
\end{align}
This is the reverse-time form of the Gaussian-to-data CDC path with
\(\sigma_{\min}=0\).  The network is not given \(\Gamma_i\); geometry changes
only the sampled state and velocity target.

\begin{table*}[!t]
\centering
\small
\setlength{\tabcolsep}{4.2pt}
\begin{tabular}{@{}p{0.16\textwidth}p{0.27\textwidth}
                    p{0.23\textwidth}p{0.23\textwidth}@{}}
\toprule
Component & Flow methods / CDC-FM & Base latent DDPM & DDPM+SDA \\
\midrule
Training data & posterior sample & posterior sample & posterior sample; rotated posterior on auxiliary branch \\
Backbone & DiT-L/2 & DiT-L/2 & DiT-L/2 \\
Effective batch & 32 & 32 & 32 \\
Optimizer & AdamW, \(2\times10^{-4}\), wd 0 & AdamW, \(2\times10^{-4}\), wd 0 & AdamW, \(2\times10^{-4}\), wd 0 \\
EMA / clipping & 0.9999 / grad-norm 1 & 0.9999 / grad-norm 1 & 0.9999 / grad-norm 1 \\
Proxy sampler & Euler, 50 steps & DDIM, 50 steps, \(\eta=0\) & DDIM, 50 steps, \(\eta=0\) \\
Final sampler & adaptive Dopri5 & native DDPM, 1,000 steps & native DDPM, 1,000 steps \\
\bottomrule
\end{tabular}
\caption{Shared and method-specific settings for the additional limited-data
baselines.  Within each comparison, methods share a fixed subset, VAE, seed
42, and horizontal flipping.}
\label{supp:tab:additional-baseline-config}
\end{table*}

\paragraph{CDC geometry estimator.}
The vectors \(m_i\in\mathbb{R}^{4096}\) are queried against their \(K=256\)
Euclidean nearest neighbors, including the query.  If \(h_i\) is the distance
to the eighth non-self neighbor, the adaptive diffusion weights are
\begin{align}
    \varepsilon_{ij}
    &=\max\{10^{-10},\,\beta h_i h_j\},
    \qquad \beta=1,
    \nonumber\\
    w_{ij}
    &=
    \frac{\exp(-\|m_i-m_j\|_2^2/\varepsilon_{ij})}
    {\max\{\sum_{\ell\in\mathcal{N}_i}
    \exp(-\|m_i-m_\ell\|_2^2/\varepsilon_{i\ell}),10^{-20}\}}.
    \label{supp:eq:cdc-weights}
\end{align}
Writing \(c_i=\sum_jw_{ij}m_j\), the local CDC matrix is
\begin{equation}
    C_i
    =
    \frac{1}{2}\sum_{j\in\mathcal{N}_i}
    w_{ij}(c_i-m_j)(c_i-m_j)^\top.
    \label{supp:eq:cdc-covariance}
\end{equation}
We retain the largest \(d_{\mathrm{CDC}}=4\) eigenpairs
\((\lambda_{ir},v_{ir})\).  Let \(r_i\) denote the nearest non-self distance
and \(\gamma=0.5\).  The covariance rescaling is
\begin{align}
    L_i
    &=\frac{(\gamma r_i)^2}{9},
    \nonumber\\
    \widehat L_i&=\min\{L_i,Q_{0.9}(\{L_j\})\},
    \nonumber\\
    \rho_i
    &=\operatorname{clip}\!\left(
        \frac{\widehat L_i}{\max\{\lambda_{i1},10^{-20}\}},
        10^{-7},1\right),
    \nonumber\\
    \widetilde\lambda_{ir}
    &=\gamma\rho_i\lambda_{ir}.
    \label{supp:eq:cdc-rescale}
\end{align}
The resulting covariance is
\(\Gamma_i=\sum_{r=1}^{4}\widetilde\lambda_{ir}v_{ir}v_{ir}^\top\).
The fixed CDC configuration is
\((K,k_{\mathrm{bw}},d_{\mathrm{CDC}},\gamma)=(256,8,4,0.5)\).

\paragraph{Base latent DDPM.}
The matched Base DDPM uses discrete time \(n\in\{0,\ldots,999\}\), a linear
variance schedule from \(\beta_0=10^{-4}\) to
\(\beta_{999}=2\times10^{-2}\), epsilon prediction, and fixed-small reverse
variance:
\begin{equation}
    x_n
    =
    \sqrt{\bar\alpha_n}x_0
    +\sqrt{1-\bar\alpha_n}\epsilon,
    \qquad
    y_n=\epsilon,
    \qquad \epsilon\sim\mathcal{N}(0,I).
    \label{supp:eq:latent-ddpm}
\end{equation}
Predicted \(x_0\) clipping and dynamic thresholding are disabled because the
scaled VAE latents are not bounded to \([-1,1]\).

\paragraph{Shifted data augmentation.}
SDA~\cite{shifted_data_augmentation} adds a shifted auxiliary diffusion path
based on ShiftDDPMs~\cite{Shiftddpms}.  The augmented endpoint is sampled from
VAE posterior parameters obtained after rotating the RGB image by
\(R\in\{90^\circ,180^\circ,270^\circ\}\); rotation precedes VAE encoding.

At timestep \(n\), draw
\begin{align}
    B_n
    &\sim\operatorname{Bernoulli}(\sqrt{\bar\alpha_n}),
    \nonumber\\
    k_n&=\left(\frac{n}{1000}\right)^2,
    \nonumber\\
    s_n
    &=B_n k_n\mu\mathbf{1},
    \qquad \mu=10.
    \label{supp:eq:sda-selection}
\end{align}
When \(B_n=1\), \(\widetilde x_0\) is a uniformly selected non-identity
rotation; when \(B_n=0\), it is the Base-DDPM endpoint.  The training pair is
\begin{align}
    x_n^{\mathrm{SDA}}
    &=
    \sqrt{\bar\alpha_n}\widetilde x_0+s_n
    +\sqrt{1-\bar\alpha_n}\epsilon,
    \nonumber\\
    y_n^{\mathrm{SDA}}
    &=
    \epsilon+\frac{s_n}{\sqrt{1-\bar\alpha_n}}.
    \label{supp:eq:sda-path-target}
\end{align}
The standard branch uses the Base-DDPM target, while the rotated auxiliary
branch receives the parabolic \(\mu=10\) shift.  Both branches minimize
epsilon-prediction MSE.  Sampling uses only the standard zero-shift reverse
process.  We report this as an SDA adaptation to latent DiT-L/2 rather than a
direct reproduction of the original pixel-space experiment.

\subsection{Stopping, Sampling, and Metrics}
\label{supp:subsec:evaluation-details}

Every \(10{,}000\) iterations, \(5{,}000\) samples are generated for proxy
FID against the full-data reference, and the iterate with the lowest observed
proxy FID is retained. At the selected checkpoint, final FID and recall
are recomputed from \(50{,}000\) newly generated samples. The matched-step
clock comparison in Appendix~\ref{supp:subsec:clock-controls} uses a
separate draw of \(5{,}000\) Dopri5 samples. Flow-based proxy evaluation uses the EMA field with
50-step Euler integration; final flow evaluation uses adaptive Dopri5 from
\(t=1\) to \(t=0\) with absolute and relative tolerances \(10^{-5}\).  The
diffusion proxy uses deterministic 50-step DDIM with leading timesteps and
\(\eta=0\); final diffusion samples use all 1,000 standard reverse-DDPM steps.
SDA sampling is zero-shift and otherwise identical to Base DDPM.

FID~\cite{fid_heusel} uses Inception-V3 features from \texttt{pytorch-fid}. Recall uses the improved
precision--recall metric~\cite{precision_recall}, VGG-16 \texttt{fc2} features, and \(k=3\)
without set-size equalization.  Decoded images are resized to \(256\) before
feature extraction.

\paragraph{Latent-noise SI.}
The stochastic interpolant (SI) baseline~\cite{stochasitc_interpolants} draws
\(z\sim\mathcal{N}(0,I)\) and uses
\begin{align}
    \gamma(t)&=\sigma\sqrt{t(1-t)},\nonumber\\
    x_t^{\mathrm{SI}}
    &=(1-t)x_0+t x_1+\gamma(t)z,\nonumber\\
    u_t^{\mathrm{SI}}
    &=x_1-x_0+
      \frac{\sigma(1-2t)}{2\sqrt{t(1-t)}}z,
    \label{supp:eq:si-path}
\end{align}
with \(t\in[10^{-5},1-10^{-5}]\) and
\(\sigma\in\{0.5,1.0\}\).  All Flow/ODE rows otherwise share the protocol
above.

\begin{figure*}[!t]
\centering
\includegraphics[width=\textwidth]{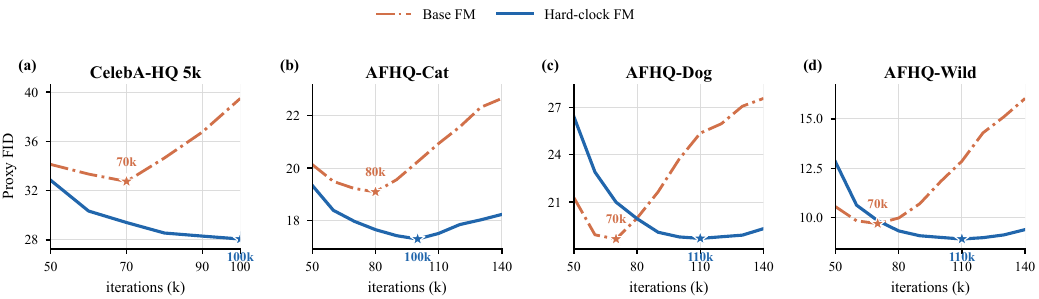}
\caption{Proxy-FID every 10k updates using 5,000 samples, with matched endpoints
at 100k for CelebA-HQ 5k and 140k for AFHQ.  Stars mark retained minima.}
\label{supp:fig:proxy-fid}
\end{figure*}

\subsection{Exact Sweep Values}
\label{supp:sec:data-sweeps}
\label{supp:subsec:sweep-values}

Table~\ref{supp:tab:sweeps} gives the Base FM and hard-clock curves in
Figure~2 of the main paper (Section~5.3). The mean-schedule markers in
that figure are reported in the main paper's Table~2.
A sign change between adjacent tested sizes defines a
cross-over bracket; no value is interpolated inside the bracket.  The
\(0.0007\) LSUN-Church recall difference at \(10\)k is treated as a tie.
The brackets describe the observed ordering for one training seed (42).
Training length varied with subset size, and each run continued for at
least 30k updates after its selected checkpoint.

\begin{table}[!htb]
\centering
\small
\setlength{\tabcolsep}{3.5pt}
\begin{tabular}{@{}llrrrr@{}}
\toprule
Dataset & \(N\)
& \multicolumn{2}{c}{FID \(\downarrow\)}
& \multicolumn{2}{c}{Recall \(\uparrow\)}\\
\cmidrule(lr){3-4}\cmidrule(lr){5-6}
& & Base FM & Ours & Base FM & Ours\\
\midrule
FFHQ & 5k  & 18.0588 & \textbf{12.7902} & 0.2357 & \textbf{0.3071}\\
& 10k      & 9.5121  & \textbf{9.0331}  & 0.3558 & \textbf{0.3906}\\
& 14k      & \textbf{7.7464} & 8.1822 & 0.3932 & \textbf{0.4274}\\
& 20k      & \textbf{6.4684} & 6.9850 & 0.4302 & \textbf{0.4407}\\
& 35k      & \textbf{5.0687} & 6.9394 & \textbf{0.4922} & 0.4628\\
& 63k      & \textbf{4.7993} & 5.6742 & \textbf{0.5083} & 0.4842\\
\midrule
CelebA-HQ & 2.5k & \textbf{18.2483} & 20.4029 & 0.1100 & \textbf{0.1275}\\
& 5k       & 17.5042 & \textbf{10.4185} & 0.1534 & \textbf{0.2810}\\
& 10k      & 8.1743 & \textbf{7.3800} & 0.3456 & \textbf{0.3573}\\
& 20k      & 5.6430 & \textbf{5.6207} & 0.4154 & \textbf{0.4233}\\
& 30k      & 5.2655 & \textbf{4.9132} & 0.4231 & \textbf{0.4390}\\
\midrule
LSUN-Church & 5k & 18.3384 & \textbf{14.2659} & 0.1985 & \textbf{0.2641}\\
& 10k      & \textbf{9.8083} & 10.4253 & 0.3596 & 0.3603\\
& 20k      & \textbf{7.5350} & 7.8724 & \textbf{0.4348} & 0.4312\\
& 50k      & \textbf{6.0911} & 7.2983 & \textbf{0.4806} & 0.4463\\
& 126,227  & \textbf{5.1697} & 6.3685 & \textbf{0.5086} & 0.4687\\
\bottomrule
\end{tabular}
\caption{Nested-subset sweeps.  The FID cross-over brackets are
\((10\text{k},14\text{k})\) for FFHQ and
\((5\text{k},10\text{k})\) for LSUN-Church.  On CelebA-HQ, hard-clock FM is
better on both metrics from 5k through 30k; its lower boundary is
\((2.5\text{k},5\text{k})\).  Bold marks the better method per metric.}
\label{supp:tab:sweeps}
\end{table}

\subsection{Proxy-FID Training Dynamics}
\label{supp:subsec:proxy-fid}

Figure~\ref{supp:fig:proxy-fid} compares the 5,000-sample Euler proxy-FID
trajectories over matched training windows. Figure~5 of the main paper
(Section~5.7) reports FID and recall from 50,000 Dopri5 samples at each
displayed CelebA-HQ 5k checkpoint. On CelebA-HQ 5k, Base FM reaches its minimum proxy FID at
70k and deteriorates by 6.74 FID points by 100k, while hard-clock FM continues
improving through 100k.  Across the three AFHQ domains, the increase from the
minimum to 140k is 3.54--8.91 points for Base FM but only 0.48--0.93 points for
hard-clock FM.  Its post-minimum degradation is therefore substantially
smaller.

\subsection{Sensitivity to Path Hyperparameters}
\label{supp:sec:sensitivity}

The parameter \(\tau_{\max}\) controls the latest unlock time and maximum
rate \((1-\tau_{\max})^{-1}\); increasing \(\kappa\) shifts
\(S=\tau_{\max}M^\kappa\) toward zero.  Base FM is recovered at
\(\tau_{\max}=0\) and approached as \(\kappa\to\infty\).
For the default \((0.8,2)\), the mean and median unlock times are
\(0.8/3\) and \(0.2\), respectively.

\begin{table}[!htb]
\centering
\small
\begin{tabular}{@{}llrr@{}}
\toprule
Axis & \((\tau_{\max},\kappa)\)
& FID \(\downarrow\) & Recall \(\uparrow\)\\
\midrule
\multicolumn{4}{@{}l}{\emph{Vary \(\tau_{\max}\), \(\kappa=2\)}}\\
& \((0.6,2)\) & 12.8862 & 0.2321\\
default & \((0.8,2)\) & 10.4185 & 0.2810\\
& \((0.9,2)\) & \textbf{10.0434} & \textbf{0.2821}\\
\midrule
\multicolumn{4}{@{}l}{\emph{Vary \(\kappa\), \(\tau_{\max}=0.8\)}}\\
& \((0.8,4)\) & 12.9082 & 0.2387\\
default & \((0.8,2)\) & 10.4185 & \textbf{0.2810}\\
& \((0.8,1)\) & \textbf{10.4169} & 0.2659\\
\bottomrule
\end{tabular}
\caption{One-factor-at-a-time sensitivity on CelebA-HQ 5k.  The same
\((0.8,2)\) default is used in all principal experiments.  Bold marks the
best value within each one-dimensional sweep.}
\label{supp:tab:sensitivity}
\end{table}

In Table~\ref{supp:tab:sensitivity}, every tested hard-clock setting improves over Base FM (FID 17.5042, recall
0.1534). On this subset, \((0.9,2)\) gives the best FID and recall in the
cutoff sweep. At fixed \(\tau_{\max}=0.8\), \(\kappa=1\) and \(2\) give
nearly identical FID, with higher recall at \(2\). Both \((0.6,2)\) and
\((0.8,4)\) have smaller unlock-time variance than the default by
the variance formula in Section~4.1 of the main paper and yield FID near 12.9. All principal experiments use the default parameters described there.

\begin{table*}[!t]
\centering
\small
\begin{tabular*}{0.95\textwidth}{@{\extracolsep{\fill}}lrrrrrrrr@{}}
\toprule
& \multicolumn{2}{c}{FFHQ 5k} & \multicolumn{2}{c}{CelebA-HQ 5k}
& \multicolumn{2}{c}{AFHQ-Cat} & \multicolumn{2}{c}{FFHQ 20k}\\
\cmidrule(lr){2-3}\cmidrule(lr){4-5}\cmidrule(lr){6-7}\cmidrule(l){8-9}
Clock & FID \(\downarrow\) & Recall \(\uparrow\) & FID \(\downarrow\) & Recall \(\uparrow\)
      & FID \(\downarrow\) & Recall \(\uparrow\) & FID \(\downarrow\) & Recall \(\uparrow\)\\
\midrule
\multicolumn{9}{@{}l}{\emph{Each method's selected checkpoint, 50,000 samples}}\\
Hard clock    & 12.79 & 0.307 & 10.42 & 0.281 & 6.28 & 0.276 & 6.99 & 0.441\\
Fixed spatial & 18.38 & 0.278 & 13.00 & 0.253 & 8.08 & 0.246 & 9.55 & 0.390\\
Scalar        & 12.60 & 0.267 & \multicolumn{2}{c}{---} & 5.02 & 0.377 & 12.44 & 0.407\\
\midrule
\multicolumn{9}{@{}l}{\emph{Common training step near the hard clock's selected checkpoint, 5,000 fresh samples}}\\
Hard clock    & 15.29 & 0.360 & 12.27 & 0.332 & 6.56 & 0.485 & 10.15 & 0.499\\
Scalar        & 28.29 & 0.352 & 16.16 & 0.356 & 9.48 & 0.219 & 17.85 & 0.443\\
\bottomrule
\end{tabular*}
\caption{Clock controls measured with Dopri5. Each pair of columns gives
FID and recall for one training set. The dash indicates an unreported
50k-sample result for the scalar clock.}
\label{supp:tab:fixed-scalar}
\end{table*}

\subsection{Control Protocols}
\label{supp:sec:controls}

The mean-schedule control is defined by Eq.~(17) of the main paper, and
its results are reported in Table~2 of the main paper (Section~5.4). The AFHQ-Cat diagnostic repeats
Base FM, the control, and hard-clock FM at seeds \(40\), \(41\), and \(42\).
For weight decay, Base FM selects
\(\lambda^\star\) by minimum FID over
\(\{0,0.01,0.05,0.1,0.2,0.3\}\), and the same
\(\lambda^\star\) is transferred to hard-clock FM without retuning.
Appendix~\ref{supp:subsec:clock-controls} gives the two additional clock
controls and the matched-step comparison of the scalar clock and the hard clock.

\subsection{Fixed Spatial and Scalar Clock Controls}
\label{supp:subsec:clock-controls}

The mean-schedule control in Section~5.4 of the main paper
averages over the clock, removing both resampling and spatial variation.
We separate these two choices using the same marginal law
\(s=0.8m^2\), \(m\sim\operatorname{Uniform}[0,1]\), in
Eqs.~(5)--(8) of the main paper. The \emph{fixed spatial clock} draws an
i.i.d.\ field once and reuses that map for every sample and update.
Locations can therefore unlock at different times, but the map is fixed
throughout training. The \emph{scalar clock} draws one fresh \(s\) for each
training sample and broadcasts it across all spatial locations and channels.
The hard clock draws a fresh field for each sample, with one unlock
time per spatial location shared across its channels.

At each method's selected checkpoint, resampling the spatial field gives
lower FID and higher recall than reusing one field in all four settings
(Table~\ref{supp:tab:fixed-scalar}, upper block). With the scalar clock,
the selected checkpoints take \(2\)--\(3.9\) times as many updates as
the hard clock's. The scalar clock attains lower FID on FFHQ 5k and
AFHQ-Cat, and higher FID on FFHQ 20k. On FFHQ 5k its lower FID comes
with lower recall, while on AFHQ-Cat both metrics improve.

At matched training steps, the hard clock has lower FID in all four
settings (lower block), including 15.29 versus 28.29 on FFHQ 5k.
Recall favors the hard clock on both FFHQ subsets
and AFHQ-Cat, and the scalar clock on CelebA-HQ 5k (0.356 vs.\ 0.332).
This comparison measures how spatial asynchrony affects performance at
a fixed number of updates. Both blocks use fresh Dopri5 samples. The
50-step Euler proxy in Appendix~\ref{supp:subsec:evaluation-details} is
used for checkpoint selection.

To quantify how much of the gain survives with a scalar clock, we compare
the matched-step FID-5k values to Base FM at its own selected checkpoint.
The Base FM values on FFHQ 5k, CelebA-HQ 5k, and AFHQ-Cat are 20.53,
20.31, and 9.93. The scalar clock gives up the full FID gain on FFHQ 5k.
On CelebA-HQ 5k and AFHQ-Cat, it retains \(52\%\) and \(13\%\) of the
gain, respectively, using
\((\mathrm{FID}_{\mathrm{base}}-\mathrm{FID}_{\mathrm{scalar}})/
  (\mathrm{FID}_{\mathrm{base}}-\mathrm{FID}_{\mathrm{HC}})\).
The corresponding fractions of the recall gain are \(85\%\), \(116\%\),
and \(12\%\) in dataset order.

\section{Unlock-Field Variants}
\label{supp:sec:unlock-variants}

All variants use \((\tau_{\max},\kappa)=(0.8,2)\).  In the default
\emph{shared} field, all latent channels at a spatial location use the same
clock.  In the \emph{per-channel} field, each channel has an independent
clock.

The \emph{saliency} field rank-normalizes a precomputed
\(32\times32\) U\({}^2\)-Net foreground map~\cite{u2-net} to
\(q_{\mathrm{sal}}\in[0,1]\), samples
\(q_{\mathrm{rand}}\sim\operatorname{Uniform}[0,1]\), and uses
\begin{equation}
    M=0.9q_{\mathrm{sal}}+0.1q_{\mathrm{rand}},
    \qquad
    S=\tau_{\max}M^\kappa.
    \label{supp:eq:saliency-clock}
\end{equation}
The foreground map is extracted once with a pretrained U\({}^2\)-Net and
adaptive-average-pooled to the \(32\times32\) latent resolution.

\begin{table}[!htb]
\centering
\small
\begin{tabular}{@{}llrr@{}}
\toprule
Dataset & Variant & FID \(\downarrow\) & Recall \(\uparrow\)\\
\midrule
AFHQ-Cat & Base FM     & 7.9350 & 0.1976\\
         & Shared      & \textbf{6.2832} & \textbf{0.2760}\\
         & Per-channel & 7.4661 & 0.2126\\
         & Saliency    & 6.7246 & 0.2415\\
\midrule
AFHQ-Dog & Base FM     & 12.9546 & 0.3974\\
         & Shared      & 11.8852 & \textbf{0.5060}\\
         & Per-channel & \textbf{11.7189} & 0.4722\\
         & Saliency    & 11.9232 & 0.5053\\
\midrule
AFHQ-Wild & Base FM     & 4.8038 & 0.1698\\
          & Shared      & 4.0724 & 0.2295\\
          & Per-channel & 4.4475 & 0.2275\\
          & Saliency    & \textbf{3.7590} & \textbf{0.3018}\\
\midrule
CelebA-HQ 30k & Base FM & 5.2655 & 0.4231\\
          & Shared      & 4.9132 & 0.4390\\
          & Per-channel & 5.2469 & 0.4308\\
          & Saliency    & \textbf{4.8552} & \textbf{0.4407}\\
\bottomrule
\end{tabular}
\caption{Unlock-field variants.  Bold marks the best hard-clock variant for
each dataset and metric.}
\label{supp:tab:variants}
\end{table}

The best variant depends on the dataset and metric (Table~\ref{supp:tab:variants}).  We use the shared field because it
requires no auxiliary model and its clock is independent of the endpoints,
as assumed in Proposition~1 of the main paper.  The
saliency field is content-dependent and is reported as an empirical ablation
only.

\section{Additional Memorization Analysis}
\label{supp:sec:memorization}

\subsection{Retrieval Validation}
\label{supp:subsec:retrieval}

For each model, \(50{,}000\) generated images are compared with the training
set.  We retrieve the \(16\) nearest candidates in VGG-16 feature space,
rerank them with LPIPS~\cite{lpips}, and retain the minimum distance.
LPIPS \(<0.2\) defines a near-replica.  The main paper reports the resulting
rates.

Table~\ref{supp:tab:retrieval-validation} checks the approximate shortlist
on \(5{,}000\) CelebA-HQ 2.5k Base-FM generations.  The near-replica mass
changes by only \(0.60\) percentage points between \(k=16\) and \(k=128\).
\begin{table}[!htb]
\centering
\small
\begin{tabular}{@{}rrrr@{}}
\toprule
\(k\) & Median LPIPS & Mass \(<0.2\) (\%) & Changed\\
\midrule
16  & 0.3095 & 19.84 & ---\\
32  & 0.3014 & 20.04 & 1,139\\
64  & 0.2957 & 20.32 & 960\\
128 & 0.2914 & 20.44 & 812\\
\bottomrule
\end{tabular}
\caption{Shortlist validation.  ``Changed'' counts retrieved neighbors that
differ from the preceding \(k\).}
\label{supp:tab:retrieval-validation}
\end{table}

\begin{figure*}[!t]
\begin{minipage}[t]{\columnwidth}
\vspace{0pt}
\centering
\includegraphics[width=.97\linewidth]{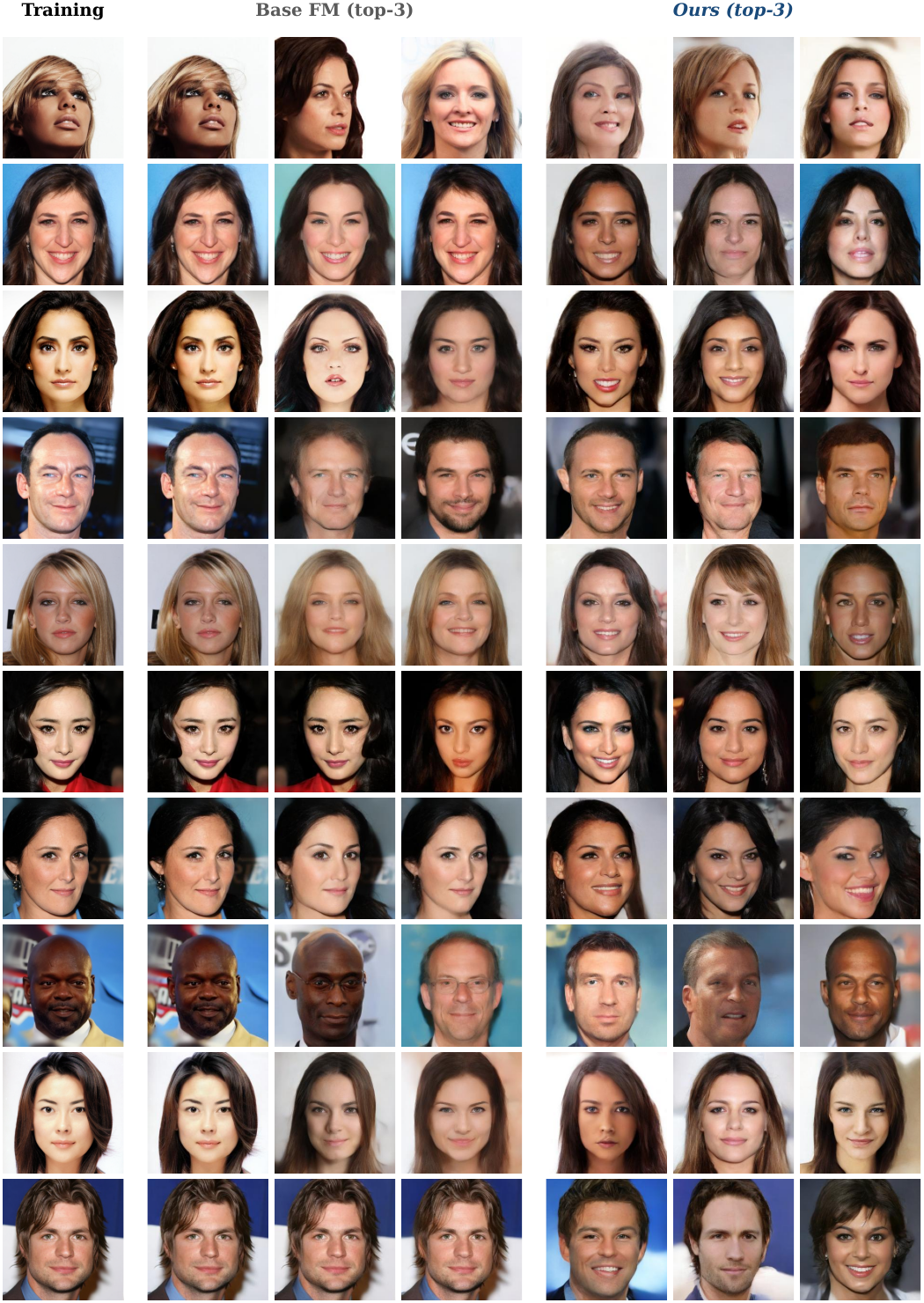}
\caption{Training-first retrieval on CelebA-HQ 2.5k. Each row shows a training image followed by the three nearest generations from each method.}
\label{supp:fig:nn-topk}
\par\medskip
\begingroup
\centering
\small
\begin{tabular}{@{}lrrr@{}}
\toprule
Training set & Cutoff & Base FM (\%) & Hard clock (\%)\\
\midrule
CelebA-HQ 2.5k & 0.1 & 11.5 & 0\\
               & 0.2 & 19.84 & 0.06\\
               & 0.3 & 45.7 & 22.5\\
\midrule
CelebA-HQ 5k   & 0.2 & 0.28 & 0.00\\
               & 0.3 & 24.2 & 16.3\\
\midrule
CelebA-HQ 30k  & 0.2 & 0.10 & 0.04\\
\midrule
AFHQ-Cat       & 0.2 & 0.02 & 0.00\\
               & 0.3 & 0.83 & 0.19\\
\bottomrule
\end{tabular}
\captionof{table}{Percentage of generations whose nearest retrieved training image falls below each LPIPS cutoff. Section~5.6 of the main paper uses \(0.2\) as its primary cutoff and tests \(0.1\) and \(0.3\) on CelebA-HQ 2.5k.}
\label{supp:tab:lpips-cutoff}
\endgroup
\end{minipage}\hfill
\begin{minipage}[t]{\columnwidth}
\vspace{0pt}
\centering
\includegraphics[width=.94\linewidth]{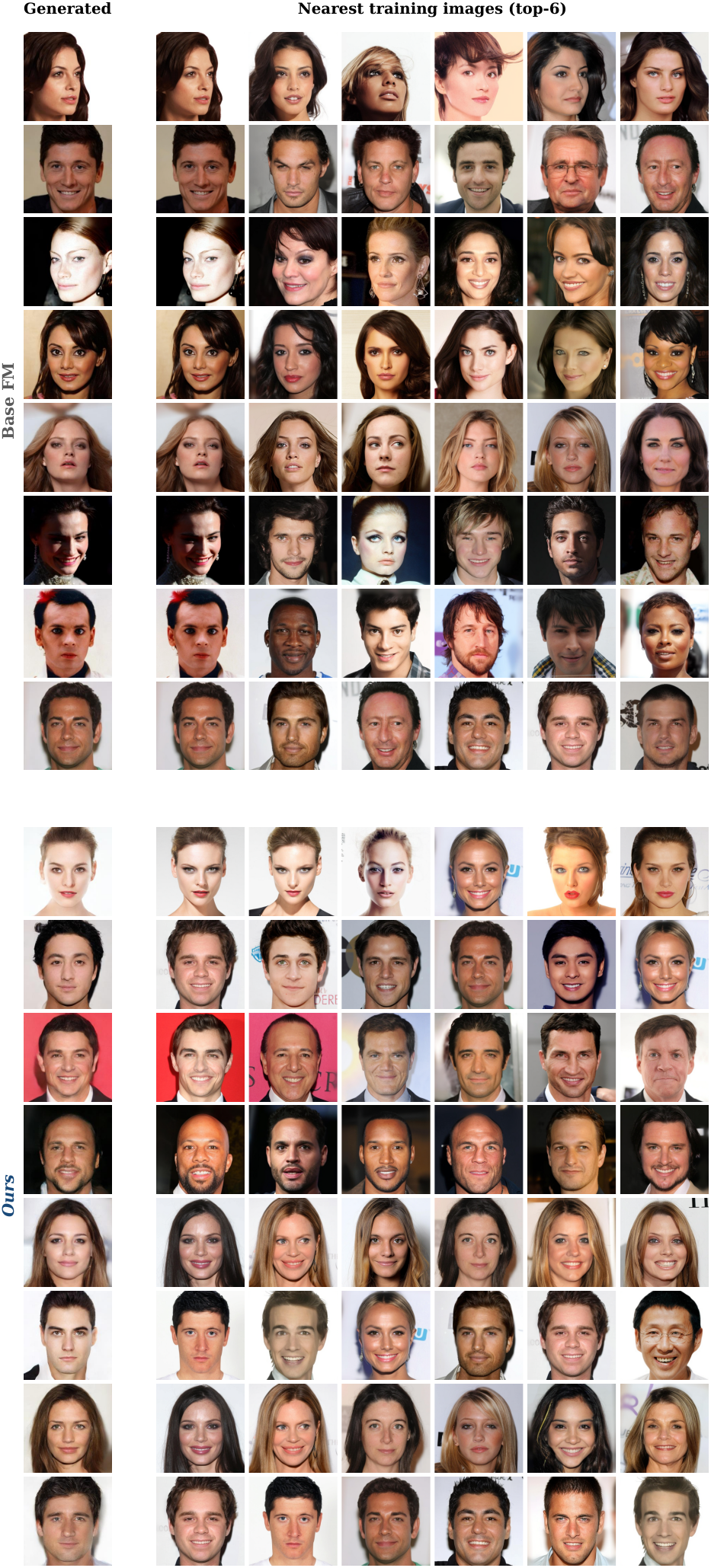}
\caption{Generation-first retrieval on CelebA-HQ 2.5k.  Each row starts
with a generated image and shows its six nearest shortlisted training
images.  The top eight rows are Base FM; the bottom eight are hard-clock FM.}
\label{supp:fig:nn-gen}
\end{minipage}
\end{figure*}

\subsection{Additional Bidirectional Retrievals}
\label{supp:subsec:additional-retrievals}

Figure~\ref{supp:fig:nn-topk} extends the training-to-generation search in Figure~4(b) of the main paper, showing three generations per method for each training image. Figure~\ref{supp:fig:nn-gen} extends the reverse search in Figure~4(a), showing six training neighbors per generated image.

\subsection{Sensitivity to the LPIPS Cutoff}
\label{supp:subsec:lpips-cutoff}

Table~\ref{supp:tab:lpips-cutoff} varies the distance cutoff while keeping
the generation-to-training retrieval procedure in
Appendix~\ref{supp:subsec:retrieval} fixed. On CelebA-HQ 2.5k, \(11.5\%\)
of Base FM samples remain below even the strictest threshold, compared with
\(0\%\) for the hard clock. At the looser cutoff of \(0.3\), the 2.5k and 5k
CelebA-HQ subsets both have appreciable mass below threshold. AFHQ-Cat has
less than \(1\%\) for both methods. In the settings evaluated at multiple cutoffs, the ordering persists as
the cutoff changes, while the absolute rates depend on it. The 30k
primary-cutoff result is also shown in Figure~3 of the main paper.

\bibliography{aaai2027}